\pdfoutput=1
\documentclass[10pt,twocolumn,letterpaper]{article}
\IfFileExists{arxiv/arxiv_main.tex}
    {\newcommand{\arxivroot}{arxiv}}
    {\newcommand{\arxivroot}{.}}
\usepackage[pagenumbers]{\arxivroot/cvpr}
\usepackage{longtable}
\usepackage{listings}
\usepackage{textcomp}
\usepackage[T1,OT1]{fontenc}
\usepackage{lineno}

\usepackage{ragged2e}
\usepackage{fvextra}
\usepackage{placeins}
\usepackage{needspace}
\usepackage{algorithm}
\usepackage{algpseudocode}
\usepackage{multirow}

\usepackage{tikz}
\usetikzlibrary{arrows.meta,calc}
\usepackage{pgfplots}
\usepackage{pgfplotstable}

\definecolor{linkblue}{rgb}{0.21,0.49,0.74}
\usepackage[pagebackref,breaklinks,colorlinks,allcolors=linkblue]{hyperref}
\hypersetup{
    pdftitle={SpatialDarwin: Harness Evolution for Spatial Reasoning},
    pdfauthor={Shwetha Ram, Fabian Caba Heilbron, Pankaj Nathani}
}
\title{SpatialDarwin: Harness Evolution for Spatial Reasoning}
\author{Shwetha Ram \qquad Fabian Caba Heilbron \qquad Pankaj Nathani\\
Adobe}

\begin{document}
\AddToHookNext{cmd/@maketitle/after}{\begin{minipage}{\textwidth}
    \centering
    \begingroup
\definecolor{draftInk}{HTML}{22272B}
\definecolor{draftMuted}{HTML}{596168}
\definecolor{draftBad}{HTML}{AA3D38}
\definecolor{draftGood}{HTML}{19735B}
\definecolor{draftFill}{HTML}{EFF6F3}
\definecolor{draftCallout}{HTML}{D62222}
\newcommand{\draftInput}[4]{%
    \begin{tikzpicture}
        \node[anchor=south west,inner sep=0,outer sep=0] (draftImage) at (0,0)
            {\includegraphics[width=\linewidth]{\arxivroot/#1}};
        \begin{scope}[x={(draftImage.south east)},y={(draftImage.north west)}]
            \draw[draw=draftCallout,line width=1.4pt,line cap=round,
                -{Stealth[length=4.8pt,width=4.2pt]},
                preaction={draw=white,line width=2.8pt}] (#2) -- (#3);
            \node[anchor=south,fill=white,fill opacity=0.95,text opacity=1,
                text=draftCallout,inner sep=1.4pt,outer sep=0,
                font=\rmfamily\bfseries\fontsize{7.8}{9.1}\selectfont] at (#2) {#4};
        \end{scope}
    \end{tikzpicture}}
\noindent
    \begin{minipage}[t]{0.51\linewidth}
        \vspace{0pt}
        \begin{tikzpicture}
        \node[inner sep=0,outer sep=0] (draftExample) {%
        \begin{minipage}{\linewidth}
        \color{draftInk}\fontsize{8}{9.5}\selectfont
        \setlength{\parindent}{0pt}
        \setlength{\parskip}{3pt}
        \begin{minipage}[c]{0.48\linewidth}
            \centering
            \textbf{Question and input views}\par\smallskip
            \begin{minipage}[t]{0.485\linewidth}
                \centering
                {\color{draftMuted}View 1}\par
                \draftInput{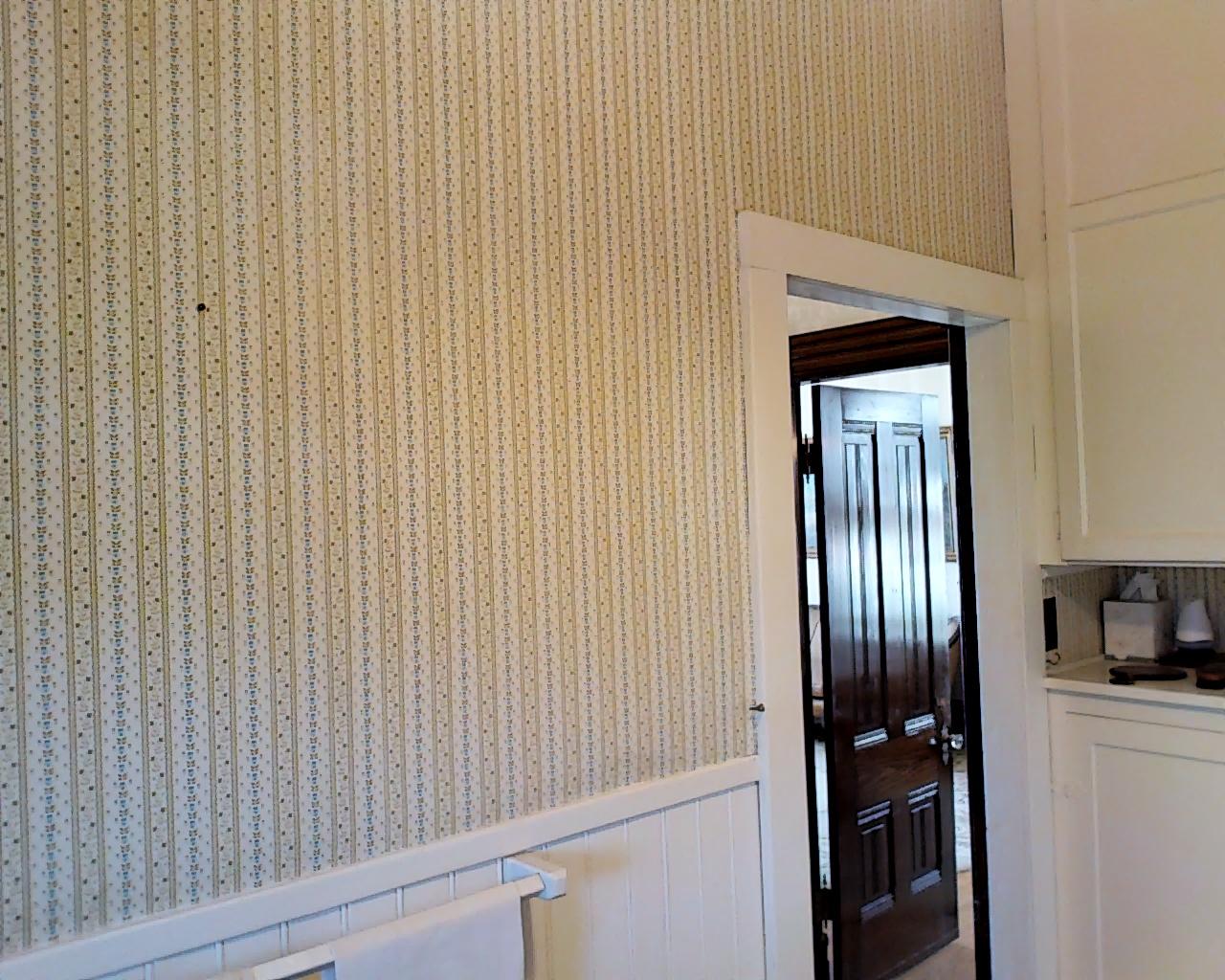}{0.47,0.75}{0.90,0.37}{Tissue box}
            \end{minipage}\hfill
            \begin{minipage}[t]{0.485\linewidth}
                \centering
                {\color{draftMuted}View 2}\par
                \draftInput{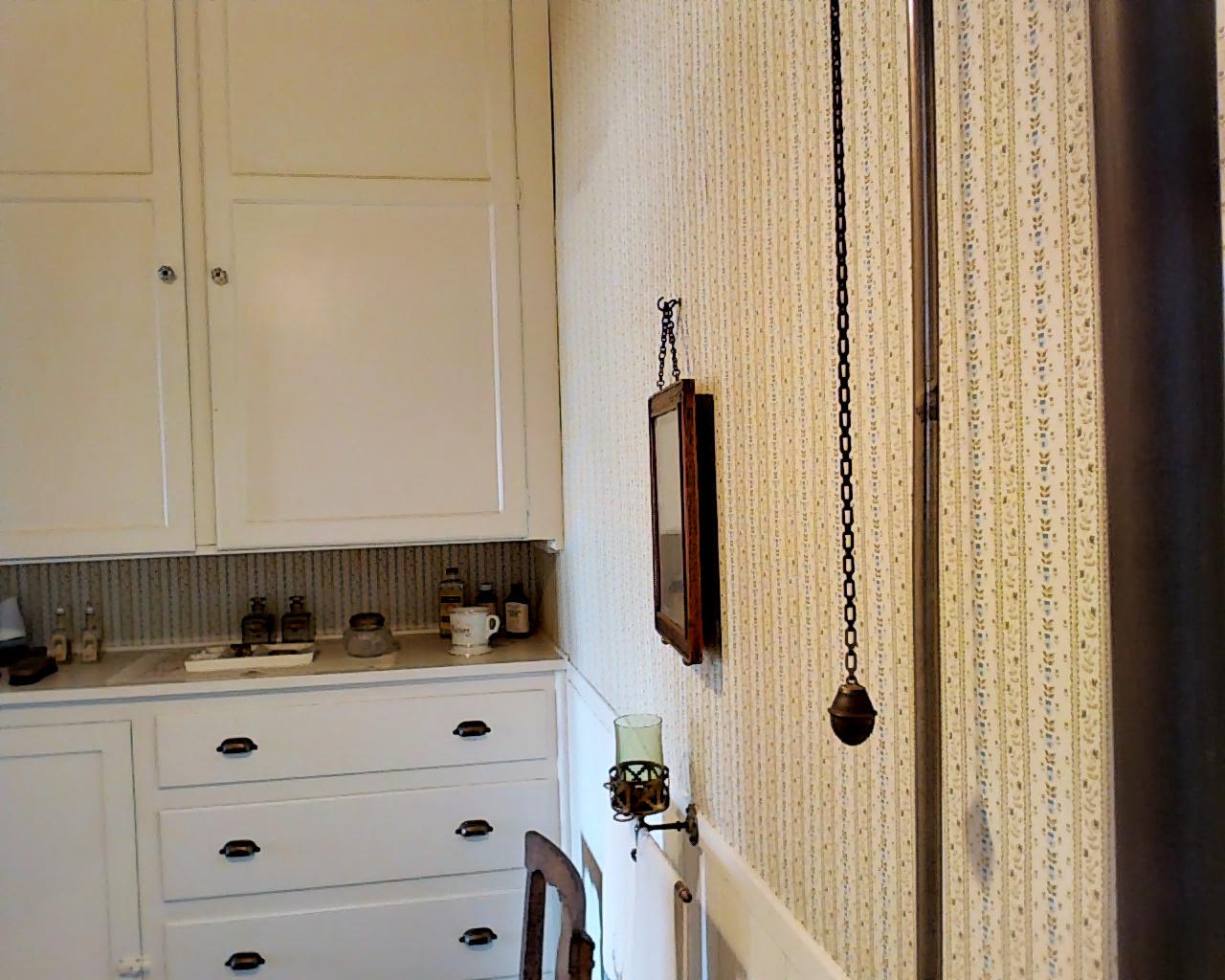}{0.69,0.75}{0.40,0.37}{Cup}
            \end{minipage}\par\smallskip
            \textbf{Question.} Which is taller, the tissue box or the white ceramic cup?\par
            {\color{draftGood}\textbf{Gold: C. Tissue box}}
        \end{minipage}\hfill
        \begin{minipage}[c]{0.48\linewidth}
            \centering
            \textbf{Seed harness + frozen policy}\par\smallskip
            {\color{draftBad}\textbf{A. White ceramic cup (incorrect)}}\par
            Compares raw pixel heights across views: box 65--70\,px; cup 75--80\,px.\par
            \vspace{2pt}
            {\centering
            \includegraphics[trim={0 0 0 50bp},clip,width=\linewidth,height=1.35cm,keepaspectratio]{\arxivroot/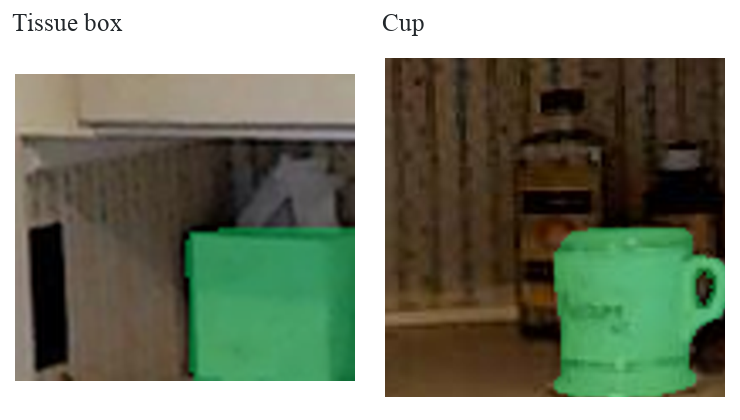}\par}
            {\centering\color{draftMuted}\fontsize{8}{9.5}\selectfont
            Segmentation masks from the two views.\par}
        \end{minipage}

        \par\vspace{6pt}\hrule\vspace{6pt}
        \begin{minipage}[c]{0.48\linewidth}
            \centering
            \textbf{Evolved harness + frozen policy}\par\smallskip
            {\color{draftGood}\textbf{C. Tissue box (correct)}}\par
            \textbf{Common ruler:} the same cabinet-to-counter gap.\par
            {\centering
            \includegraphics[trim={0 0 0 22bp},clip,width=\linewidth,height=2.016cm,keepaspectratio]{\arxivroot/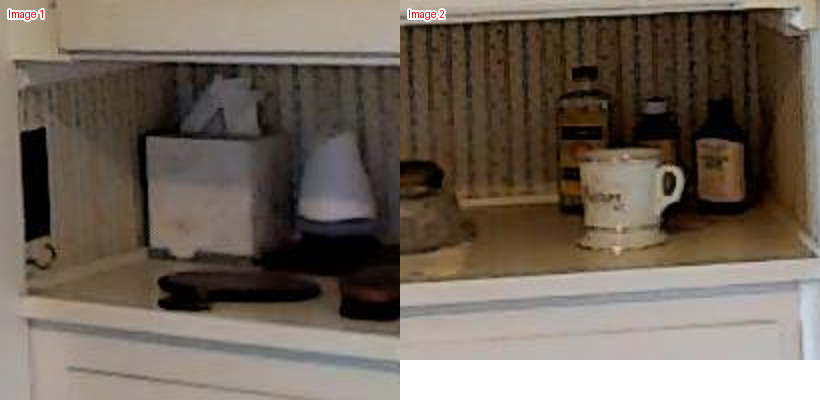}\par}
            {\centering\color{draftMuted}\fontsize{8}{9.5}\selectfont
            Policy-generated contact sheet.\par}
        \end{minipage}\hfill
        \begin{minipage}[c]{0.48\linewidth}
            \centering
            \textbf{Evolved guidance / correction}\par\smallskip
            \setlength{\fboxsep}{4pt}
            \colorbox{draftFill}{\parbox{\dimexpr\linewidth-2\fboxsep\relax}{%
                \centering\fontsize{7.8}{9.1}\selectfont
                ``Raw pixels and the size of unrelated nearby furniture are not a cross-image ruler. Transfer scale only through a demonstrably identical object, repeated construction unit, shared plane with usable perspective, or reliable common reconstruction\ldots''}}\par
            \vspace{4pt}
            \textbf{Correction:} Transfer scale via shared structure.
        \end{minipage}
        \end{minipage}};
        \draw[line width=0.4pt] (draftExample.north) -- (draftExample.south);
        \end{tikzpicture}
    \end{minipage}\hfill
    \begin{minipage}[t]{0.46\linewidth}
        \vspace{0pt}
        \centering
        \begingroup
\definecolor{altInk}{HTML}{272B38}
\definecolor{altMuted}{HTML}{747B89}
\definecolor{altGrid}{HTML}{E3E5EB}
\definecolor{altMean}{HTML}{2B7A4B}
\definecolor{altAllo}{HTML}{9A7427}
\definecolor{altGCA}{HTML}{C2522B}
\definecolor{altMSSR}{HTML}{007F86}
\definecolor{altPrior}{HTML}{1F77B4}
\definecolor{altTTC}{HTML}{7B4AB5}
\begin{tikzpicture}
    \begin{axis}[
        compat=1.18,
        width=\linewidth,height=8cm,
        font=\rmfamily\fontsize{8}{9.5}\selectfont,
        label style={font=\rmfamily\fontsize{8}{9.5}\selectfont},
        tick label style={font=\rmfamily\fontsize{8}{9.5}\selectfont,text=altInk},
        axis lines=left,
        axis line style={draw=altMuted,line width=.5pt},
        tick style={draw=altMuted,line width=.5pt},
        xmode=log,log basis x=10,
        xmin=3000,xmax=650000,ymin=50,ymax=78,
        xtick={5000,10000,30000,100000,300000},
        xticklabels={5k,10k,30k,100k,300k},
        ytick={50,55,60,65,70,75},
        minor x tick num=0,
        ymajorgrids=true,grid style={draw=altGrid,line width=.4pt},
        xlabel={Inference tokens / question (log scale)},
        ylabel={MMSI test accuracy (\%)},
        every axis plot/.append style={only marks},
        clip=false,
    ]
        \addplot[color=altMuted,mark=*,mark size=2.3pt,
            error bars/.cd,y dir=both,y explicit,
            error bar style={line width=.7pt},
            error mark options={rotate=90,mark size=2pt,line width=.7pt}]
            coordinates {(4343,52.95) +- (0,0.64)};
        \addplot[color=altAllo,mark=triangle*,mark size=2.7pt]
            coordinates {(13631,55.43)};
        \addplot[color=altGCA,mark=o,mark size=2.7pt,
            mark options={fill=white,line width=.9pt}]
            coordinates {(137878,56.43)};
        \addplot[color=altMSSR,mark=pentagon*,mark size=2.7pt]
            coordinates {(57093,56.43)};
        \addplot[color=altPrior,mark=square,mark size=2.7pt,
            mark options={fill=white,line width=.9pt}]
            coordinates {(51996,62.14)};
        \addplot[color=altPrior,mark=square*,mark size=2.7pt]
            coordinates {(337506,70.57)};
        \addplot[color=altMean,mark=diamond*,mark size=3.5pt,
            error bars/.cd,y dir=both,y explicit,
            error bar style={line width=.85pt},
            error mark options={rotate=90,mark size=2.2pt,line width=.85pt}]
            coordinates {(27379,69.29) +- (0,0.65)};
        \addplot[color=altTTC,sharp plot,solid,line width=.8pt,
            mark=*,mark size=1.5pt]
            table[x=tokens,y=accuracy,col sep=comma]{\arxivroot/figures/seed_ttc_tools_code.csv};
        \node[anchor=south,align=center,text=altTTC,yshift=2pt,
            font=\rmfamily\fontsize{8}{9.5}\selectfont]
            at (axis cs:19282.819048,64.3) {Test Time Compute\\(tools + code seed)};
        \node[anchor=north,text=altTTC,yshift=-3pt,
            font=\rmfamily\fontsize{8}{9.5}\selectfont]
            at (axis cs:19282.819048,63.482143) {$k=1$};
        \node[anchor=north,text=altTTC,yshift=-3pt,
            font=\rmfamily\fontsize{8}{9.5}\selectfont]
            at (axis cs:77131.276190,66.151786) {$k=4$};
        \node[anchor=south,text=altTTC,yshift=3pt,
            font=\rmfamily\fontsize{8}{9.5}\selectfont]
            at (axis cs:154262.552381,67.157643) {$k=8$};
        \node[anchor=north,text=altTTC,yshift=-3pt,
            font=\rmfamily\fontsize{8}{9.5}\selectfont]
            at (axis cs:308525.104762,66.857571) {$k=16$};
        \node[anchor=west,text=altMuted,font=\rmfamily\fontsize{8}{9.5}\selectfont]
            at (axis cs:5200,52.95) {One-call baseline};
        \node[anchor=south,text=altAllo,yshift=3pt,
            font=\rmfamily\fontsize{8}{9.5}\selectfont]
            at (axis cs:13631,55.43) {AlloSpatial};
        \node[anchor=north,align=center,text=altGCA,
            font=\rmfamily\fontsize{8}{9.5}\selectfont]
            at (axis cs:155000,55.8) {GCA};
        \node[anchor=north,text=altMSSR,yshift=-2pt,
            font=\rmfamily\fontsize{8}{9.5}\selectfont]
            at (axis cs:57093,56.43) {MSSR};
        \node[anchor=north west,align=left,text=altPrior,xshift=4pt,yshift=-2pt,
            font=\rmfamily\fontsize{8}{9.5}\selectfont]
            at (axis cs:51996,62.14) {SpatialClaw\\(reduced budget)\\\textbf{62.14\%}};
        \node[anchor=south east,align=right,text=altPrior,
            font=\rmfamily\fontsize{8}{9.5}\selectfont]
            at (axis cs:620000,70.7) {SpatialClaw\\\textbf{70.57\%}};
        \node[anchor=south,align=center,text=altMean,
            font=\rmfamily\bfseries\fontsize{8}{9.5}\selectfont]
            at (axis cs:27379,70.5) {Ours (3-run mean)\\69.29\% $\pm$ 0.65~pp};
    \end{axis}
\end{tikzpicture}
\endgroup

    \end{minipage}

\endgroup

    \newcommand{\SpatialDarwinTeaserCaption}{\textbf{SpatialDarwin evolves spatial reasoning harness with a frozen policy.}
Left: An example of improved spatial reasoning with harness evolution.
The evolved harness guides the policy to use a shared structural reference, correcting a cross-view scale error.
Right: The evolved harnesses approach the best hand-designed harness performance while using more than 12$\times$ fewer inference tokens / question.}

    \captionof{figure}{\SpatialDarwinTeaserCaption}
    \label{fig:combined-teaser}
\end{minipage}
\vspace{4pt}}
\maketitle
\begingroup
\begin{abstract}
Spatial reasoning remains challenging for frontier vision-language models (VLMs).
Recent hand-designed harnesses substantially improve spatial reasoning, suggesting that much of the gap is procedural, not perceptual: the model often sees the right evidence but combines it wrongly.
We study whether autonomous harness evolution, which has improved other reasoning-heavy tasks, can close this gap, and what it discovers when it does.
In SpatialDarwin, a VLM coding agent evolves the spatial reasoning harness around a frozen policy under three conditions: prompt-alone, prompt-and-tools, and prompt + tools + code.
Evolution improves held-out performance in every condition.
Across independent runs, the harnesses converge on well-known multi-view procedures and evolved tools echo classical vision, including SIFT matching and optical flow.
Starting from a minimal seed harness, our evolved harnesses approach the strongest expert-designed harness on MMSI-Bench (69.3\% mean over three runs vs 70.6\%) while using more than 12$\times$ fewer inference tokens per question.
Because it reflects the structure of the problem rather than quirks of a benchmark or model, it transfers zero-shot to five unseen benchmarks and five unseen policies.
Project page: \url{https://spatialdarwin.github.io}
\end{abstract}
\section{Introduction}
\label{sec:intro}

Imagine showing a VLM two photos of a kitchen and asking: which is taller, the tissue box or the cup? (\cref{fig:combined-teaser}, left). The answer depends on quantities no single image provides, such as a shared scale, the camera motion between views, and the 3D layout. Spatial reasoning asks a model to ground language in the physical world in exactly this way, and even frontier VLMs struggle at it \cite{yang2026mmsibench,wang2026mindcube}. A fluent chain of thought can be confidently wrong.

Well-designed harnesses narrow this gap.
A harness is the scaffold around a model: the prompts, tools and executable workflows through which it acquires evidence, reasons and produces an answer.
Equipping a VLM with specialist perception tools, explicit spatial representations and executable computation substantially improves spatial reasoning~\cite{chen2026gca,cho2026spatialclaw,dai2026sagent,guo2026pursuing,luo2026pyspatial,ruan2026allospatial}.
The model's weights do not change.
What changes is how it is instructed to gather and combine evidence.
This suggests the gap is largely procedural: the model often sees the right evidence but combines it wrongly.
It needs a better manual, not a better eye.

If the missing ingredient is procedure, it should be discoverable. Yet most harnesses are designed by hand: a laborious process that can yield inefficient harnesses and leave much of the design space unexplored. Instead, we let the harness evolve: starting from a simple seed harness, an LLM-based evolver iteratively improves it, guided by its train-set performance and the history of previous attempts. The policy VLM stays frozen throughout, and the final product is an evolved harness.

Returning to the kitchen example from the opening, Figure~\ref{fig:combined-teaser} (left) shows what evolution changes.
With the seed harness, segmentation correctly isolates the tissue box and the ceramic cup in both views.
The policy then compares their pixel heights (65--70~px vs 75--80~px) and answers ``cup''.
But the two views share no scale, so this comparison is invalid.
The evolved harness leaves perception unchanged and changes the procedure.
It measures both objects against a reference visible in both views, the cabinet-to-counter gap, and the answer becomes ``tissue box''.
Classical multi-view geometry has codified such procedures for decades: fix a frame, establish correspondences, separate camera from scene motion, and assess uncertainty~\cite{hartley2004multiple,lowe2004distinctive,lucas1981iterative,horn1981determining,fischler1981random}.

Autonomous harness evolution has improved reasoning-heavy tasks such as math and code~\cite{lee2026metaharness,lin2026ahe,agrawal2026gepa,zhang2026dgm}, and spatial reasoning is reasoning-heavy too.
We therefore ask whether it can improve spatial reasoning without human design, and what procedures it discovers.

Our contributions are twofold. First, we introduce \textbf{SpatialDarwin}, a controlled framework to study harness evolution for spatial reasoning.
A coding-agent evolver edits the harness (prompts, tools, workflows) around a frozen VLM policy, with access to all prior versions, traces and outcomes.
Three nested settings vary what the evolver may edit and the policy may use (prompt-alone, prompt-and-tools, prompt + tools + code), and evolver and policy can be swapped independently.

Second, we use it to study what an evolving harness discovers, what evolution contributes in each setting, and whether the results transfer.
We find that evolved harnesses:
\begin{itemize}[topsep=2pt]

\item \textbf{Improve performance in every harness setting.}
    Accuracy improves by +7.7~pp in prompt-alone, +4.2~pp in prompt-and-tools and +5.9~pp in prompt + tools + code, with the highest accuracy (69.3\%) when language guidance, tool surface and code execution are jointly evolved (\cref{tab:mmsi_policy_baseline}).
    Evolution also yields gains across different evolver and policy models (\cref{fig:model-choices}).

    \item \textbf{Are accurate and efficient.}
    They outperform AlloSpatial~\cite{ruan2026allospatial}, GCA~\cite{chen2026gca} and MSSR~\cite{guo2026pursuing}, and come within 1.3~pp of SpatialClaw~\cite{cho2026spatialclaw} on average (69.3\% vs 70.6\%), using more than 12$\times$ fewer inference tokens (27k vs 338k) and 2.8 rather than 17.0 model calls per question (\cref{fig:combined-teaser}, right; \cref{tab:mmsi_methods}).
    The one-time evolution cost is recovered after a few hundred questions (\cref{sec:evolution_cost}).

    \item \textbf{Transfer to unseen benchmarks and policies.}
    Without further evolution or selection, they improve five unseen benchmarks (BLINK, CV-Bench 3D, ERQA, MindCube, SPAR-Bench) and five unseen policies, including a 12~pp gain for the frontier GPT-6 Astra (\cref{tab:benchmark_transfer,tab:tool_code_model_transfer}).
\end{itemize}

Furthermore, evolved harnesses repeatedly mirror classical multi-view procedures: they bind the reference frame before answering, match landmarks across views, and separate camera from object motion (\cref{tab:harness-strategies}).
When tools are available, they also treat pose, depth and mask estimates as fallible evidence and write tools that echo classical vision, such as SIFT matching and optical flow (\cref{tab:selected-harness-tools}).

\section{Related work}
\label{sec:related_work}

Hand-designed harnesses improve pretrained VLMs on spatial tasks~\cite{chen2026gca,cho2026spatialclaw,dai2026sagent,guo2026pursuing,luo2026pyspatial,ruan2026allospatial,anonymous2026sagenttwo,sun2026cross,chen2026vantage,wu2026spatialscore,zhang2026think3d,ropero2026riemind,ma2024spatialpin,wang2026spatialharness,glantz2026seeing,yu2026citytoolvqa,zhou2026spatialcli,chen2026spacetools}. Many build on the idea of an LLM writing programs over vision tools, pioneered by VisProg~\cite{gupta2023visprog} and ViperGPT~\cite{suris2023vipergpt}.
They differ widely in design and cost, and each is tuned by hand: pySpatial generates programs over spatial tools~\cite{luo2026pyspatial}, GCA formalizes tasks before constrained computation~\cite{chen2026gca}, SpatialClaw exposes a stateful code-execution interface~\cite{cho2026spatialclaw}, and AlloSpatial maps egocentric views into an allocentric cognitive map~\cite{ruan2026allospatial}.
They show that the right harness can substantially improve spatial reasoning, which motivates our question: can such harnesses be evolved autonomously, and what designs and costs would evolution converge to?\par

Optimizing prompts, programs and agent designs from execution feedback works well on reasoning-heavy text tasks.
DSPy, TextGrad and GEPA optimize prompts or programs~\cite{khattab2024dspy,yuksekgonul2025textgrad,agrawal2026gepa}, AgentOptimizer, ADAS and AFlow search over tools and code-represented workflows~\cite{zhang2024agentoptimizer,hu2025adas,zhang2025aflow}, and SICA and the Darwin G\"odel Machine revise executable agents from past outcomes~\cite{robeyns2025sica,zhang2026dgm}.
Closest to our setting, Meta-Harness, Agentic Harness Engineering and RRSI evolve harnesses around frozen models using source histories, diagnostics and raw trajectories~\cite{lee2026metaharness,lin2026ahe,xia2026rrsi}.
Other works jointly adapt harnesses and model weights, including WHALE, HarnessForge, HarnessX, HASE, Co-Harness, Continual Harness and Evo$^2$~\cite{kim2026whale,chen2026harnessforge,chen2026harnessx,luo2026hase,chen2026coharness,karten2026continual,xu2026evo2}.
We study frozen-policy harness adaptation; joint training with model weights is outside the scope of this work.

In vision, harness adaptation has been explored for 2D visual question answering and computer control (CRAFT, TroVE, AvaTaR, Cradle)~\cite{yuan2023craft,wang2024trove,wu2024avatar,tan2024cradle}, video (MetaVideoAgent, VideoHarness-RSI)~\cite{cui2026metavideo,xu2026videoharness}, and embodied agents (AgentCanvas, Zetta, RHO)~\cite{zhou2026agentcanvas,ding2026zetta,elmaaroufi2026rho}.
Contemporaneous work extends this to long video, GUI agents, robot manipulation and navigation, and 3D reconstruction~\cite{luo2026videorsi,luo2026videoevolve,xu2026videoevoharness,yang2026guiharvest,wei2026scaleselection,zhao2026navharness,yao2026sceneevolve}.

Spatial reasoning work has mostly evolved or adapted a predefined artifact class with a purpose-built update mechanism: VADAR and TVP induce reusable APIs and tool libraries~\cite{marsili2025vadar,wu2026tvp}, LaSP revises relation encoders~\cite{mi2025lasp}, NeSy-Spatial evolves skills and geometry code online~\cite{tian2026nesy}, Skill-3D and Spatial Memory Agent adapt guidance or memory~\cite{li2026skill3d,zhang2026spatialmemory}, and SHAPER evolves planning skills and a bounded context builder for embodied tasks~\cite{wang2026shaper}.
Contemporaneous SpatialSkill evolves skills in a natural-language manual~\cite{zuo2026spatialskill}, and EvoSpatial evolves skills and tools ~\cite{yu2026evospatial}.

In contrast, we study full harness evolution under three harness settings (prompt-alone, prompt-and-tools, and prompt + tools + code), each widening the scope of what can be evolved.
We adopt a deliberately general setup in which the evolver has filesystem access to all history and observations and can edit the harness directly.
This is most similar to Meta-Harness~\cite{lee2026metaharness} and related history-informed approaches~\cite{lin2026ahe,xia2026rrsi}.
Rather than proposing a new harness evolution procedure, we use this setup as a vehicle to ask what an evolving harness converges to on spatial reasoning, what evolution contributes under different conditions, and whether the result transfers.
Because prior studies differ in feedback and selection access, for example Meta-Harness searches and evaluates its coding results on the same TerminalBench-2 tasks~\cite{lee2026metaharness}, we distinguish training-time editing, withheld validation selection, and test/transfer evaluation, clearly separating search/train set improvements from held-out generalization, and compare against a test-time compute baseline~\cite{wang2026rethinkingevaluationharnessevolution}.
\begin{figure*}[!t]
    \centering
    \resizebox{0.95\textwidth}{!}{
\begingroup
\definecolor{evoInk}{HTML}{2A2D2B}
\definecolor{evoMuted}{HTML}{606660}
\definecolor{evoLine}{HTML}{BBC0BC}
\definecolor{evoFixed}{HTML}{7A7F83}
\definecolor{evoFixedLight}{HTML}{F1F2F4}
\definecolor{evoIce}{HTML}{2874A6}
\definecolor{evoHarness}{HTML}{506557}
\definecolor{evoHarnessLight}{HTML}{EFF4F0}
\definecolor{evoHeldout}{HTML}{6F6B63}
\definecolor{evoHeldoutLight}{HTML}{F5F4F1}
\begin{tikzpicture}[
    x=1cm,y=1cm,
    font=\sffamily\fontsize{8}{9.5}\selectfont,
    text=evoInk,
    box/.style={draw=evoLine,fill=white,line width=.55pt,
        align=center,inner sep=4pt,font=\sffamily\fontsize{8}{9.5}\selectfont},
    editable/.style={box,draw=evoHarness,fill=evoHarnessLight,text=evoInk,line width=.7pt},
    frozen/.style={box,draw=evoFixed,fill=evoFixedLight},
    heldout/.style={box,draw=evoHeldout,fill=evoHeldoutLight},
    heading/.style={text=evoInk,font=\sffamily\bfseries\fontsize{9}{10.5}\selectfont,
        anchor=center,align=center},
    boxtitle/.style={font=\sffamily\bfseries\fontsize{8}{9.5}\selectfont,
        anchor=west},
    note/.style={font=\sffamily\fontsize{7}{8.5}\selectfont,
        text=evoMuted,align=center},
    flow/.style={-{Stealth[length=3.5pt,width=2.7pt]},draw=evoMuted,line width=.65pt},
    editflow/.style={flow,draw=evoHarness},
    inspect/.style={flow,dashed},
    pics/evofreeze/.style={code={
        \foreach \angle in {0,60,120,180,240,300} {
            \draw[evoIce,line width=.65pt,line cap=round]
                (0,0) -- (\angle:.12);
            \draw[evoIce,line width=.65pt,line cap=round]
                (\angle:.075) -- ++({\angle+50}:.045);
            \draw[evoIce,line width=.65pt,line cap=round]
                (\angle:.075) -- ++({\angle-50}:.045);
        }
    }}
]
    \path[use as bounding box] (0,0.15) rectangle (17.4,7.22);
    \draw[evoHarness,line width=1.5pt] (0,6.65) -- (4.15,6.65);
    \draw[evoHarness,line width=1.5pt] (4.75,6.65) -- (11.3,6.65);
    \draw[evoHarness,line width=1.5pt] (12,6.65) -- (17.4,6.65);

    \node[heading] at (2.15,7.02) {(a) Policy + harness};
    \node[editable,minimum width=3.55cm,minimum height=.65cm] (seed) at (2.15,6.12)
        {\textbf{Minimal scaffold} $h_0$};
    \node[editable,minimum width=3.55cm,minimum height=1.44cm] (components) at (2.15,4.18) {};
    \node[boxtitle] at ($(components.north west)+(.35,-.28)$) {Editable harness $h_t$};
    \node[note] at ($(components.center)+(0,.06)$) {Reusable spatial procedures};
    \node[text=evoInk,font=\sffamily\fontsize{6.5}{8}\selectfont] at ($(components.center)+(0,-.38)$)
        {Prompts \;\textbullet\; Tools \;\textbullet\; Workflows};
    \node[frozen,minimum width=3.55cm,minimum height=.98cm] (policy) at (2.15,2.08) {};
    \pic at ($(policy.north west)+(.24,-.26)$) {evofreeze};
    \node[boxtitle] at ($(policy.north west)+(.49,-.26)$) {Frozen policy};
    \node[note] at ($(policy.center)+(0,-.21)$) {$\pi_\theta$ \;\textbullet\; Weights unchanged};
    \draw[editflow] (seed.south) -- (components.north);
    \draw[flow] (components.south) -- node[right,note] {guides policy} (policy.north);

    \node[heading] at (8.025,7.02) {(b) Training-only evolution};
    \node[box,minimum width=5.96cm,minimum height=.7cm] (train) at (8.02,6.12)
        {\textbf{Train set} \quad Questions + images};
    \node[editable,minimum width=2.76cm,minimum height=.98cm] (harness) at (6.53,4.65)
        {\textbf{Harness} $h_t$\\Current version};
    \node[frozen,minimum width=2.76cm,minimum height=.98cm] (execute) at (9.83,4.65) {};
    \pic at ($(execute.north west)+(.24,-.26)$) {evofreeze};
    \node[boxtitle] at ($(execute.north west)+(.49,-.26)$) {Frozen policy};
    \node[note] at (9.83,4.43) {$\pi_\theta$ \;\textbullet\; Execute under $h_t$};
    \node[box,minimum width=2.76cm,minimum height=1.05cm,
        font=\sffamily\fontsize{7.5}{9}\selectfont] (traces) at (9.83,3.12)
        {\textbf{One full train pass}\\All outputs + traces\\
        {\fontsize{6.5}{8}\selectfont(successful and unsuccessful)}};
    \node[box,minimum width=2.76cm,minimum height=1.05cm,
        font=\sffamily\fontsize{7.5}{9}\selectfont] (evolver) at (6.53,3.12)
        {\textbf{Coding-agent evolver}\\Inspect evidence\\Revise harness};
    \node[box,minimum width=5.96cm,minimum height=1.0cm,
        font=\sffamily\fontsize{7.5}{9}\selectfont] (history) at (8.02,1.8)
        {\textbf{Evolution workspace}\\Gold answers + recorded reasoning;\\harness versions, edits + execution outcomes};
    \draw[flow] ($(train.south -| execute.north)$) -- (execute.north);
    \coordinate (trainAccessLane) at ($(evolver.west)+(-.38,0)$);
    \draw[inspect] (train.west) -| (trainAccessLane) -- (evolver.west);
    \draw[flow] (harness.east) -- (execute.west);
    \draw[flow] (execute.south) -- (traces.north);
    \draw[inspect] (traces.west) -- (evolver.east);
    \draw[editflow] (evolver.north) -- node[right,note,text=evoHarness] {$h_{t+1}$} (harness.south);
    \draw[flow] (traces.south) -- ($(history.north -| traces.south)$);
    \draw[inspect] ($(history.north -| evolver.south)$) -- (evolver.south);
    \node[note] at (8.02,.9) {Repeat with $h_{t+1}$; retain every trace.};

    \node[heading] at (14.575,7.02) {(c) Held-out selection + test};
    \node[editable,text width=4.35cm,minimum width=4.66cm,minimum height=.7cm] (candidates) at (14.57,6.12)
        {\textbf{Harness candidates} $\{h_t\}$};
    \coordinate (exportLane) at ($(traces.east)+(.16,0)$);
    \draw[editflow] (history.east) -- (exportLane |- history.east)
        -- node[pos=.85,left=2pt,inner sep=.5pt,fill=white,note,text=evoInk,
            font=\sffamily\bfseries\fontsize{7.5}{9}\selectfont] {export} (exportLane |- candidates.west)
        -- (candidates.west);
    \node[heldout,text width=4.35cm,minimum width=4.66cm,minimum height=.78cm] (validation) at (14.57,4.66)
        {\textbf{Validation set}\\Select a harness};
    \node[frozen,minimum width=4.66cm,minimum height=1.04cm] (finalpair) at (14.57,3.18) {};
    \pic at ($(finalpair.north west)+(.24,-.26)$) {evofreeze};
    \node[boxtitle,anchor=center] at ($(finalpair.north)+(0,-.26)$) {Fixed final system};
    \node[note] at (14.57,2.94) {Frozen policy $\pi_\theta$ + selected harness $h^*$};
    \node[heldout,text width=4.35cm,minimum width=4.66cm,minimum height=.78cm] (test) at (14.57,1.74)
        {\textbf{Test set}\\Evaluate the fixed pair $(\pi_\theta, h^*)$};
    \draw[flow] (candidates.south) -- (validation.north);
    \draw[flow] (validation.south) -- node[right,note] {$h^*$} (finalpair.north);
    \draw[flow] (finalpair.south) -- (test.north);
    \node[note,text=evoHeldout] at (14.57,.96) {No held-out feedback to the evolver.};

    \node[note] (legendEditable) at (4.6,.32) {Editable harness};
    \node[note] (legendFixed) at (8.8,.32) {Fixed component};
    \node[note] (legendHeldout) at (13,.32) {Held-out data};
    \draw[fill=evoHarnessLight,draw=evoHarness,line width=.55pt]
        ($(legendEditable.west)+(-.3,-.095)$) rectangle ($(legendEditable.west)+(-.08,.095)$);
    \draw[fill=evoFixedLight,draw=evoFixed,line width=.55pt]
        ($(legendFixed.west)+(-.3,-.095)$) rectangle ($(legendFixed.west)+(-.08,.095)$);
    \draw[fill=evoHeldoutLight,draw=evoHeldout,line width=.55pt]
        ($(legendHeldout.west)+(-.3,-.095)$) rectangle ($(legendHeldout.west)+(-.08,.095)$);
\end{tikzpicture}
\endgroup}
    \caption{\textbf{SpatialDarwin overview.}
    (a) Evolve prompts, tools, and workflows around a frozen policy.
    (b) Each iteration runs the full training set once; the coding evolver uses all traces and edit history to revise the harness.
    (c) Held-out validation selects a harness for fixed-pair test evaluation, without feedback to evolution.
    Snowflakes mark frozen policies; dashed arrows indicate evidence access.}
    \label{fig:overview}
\end{figure*}
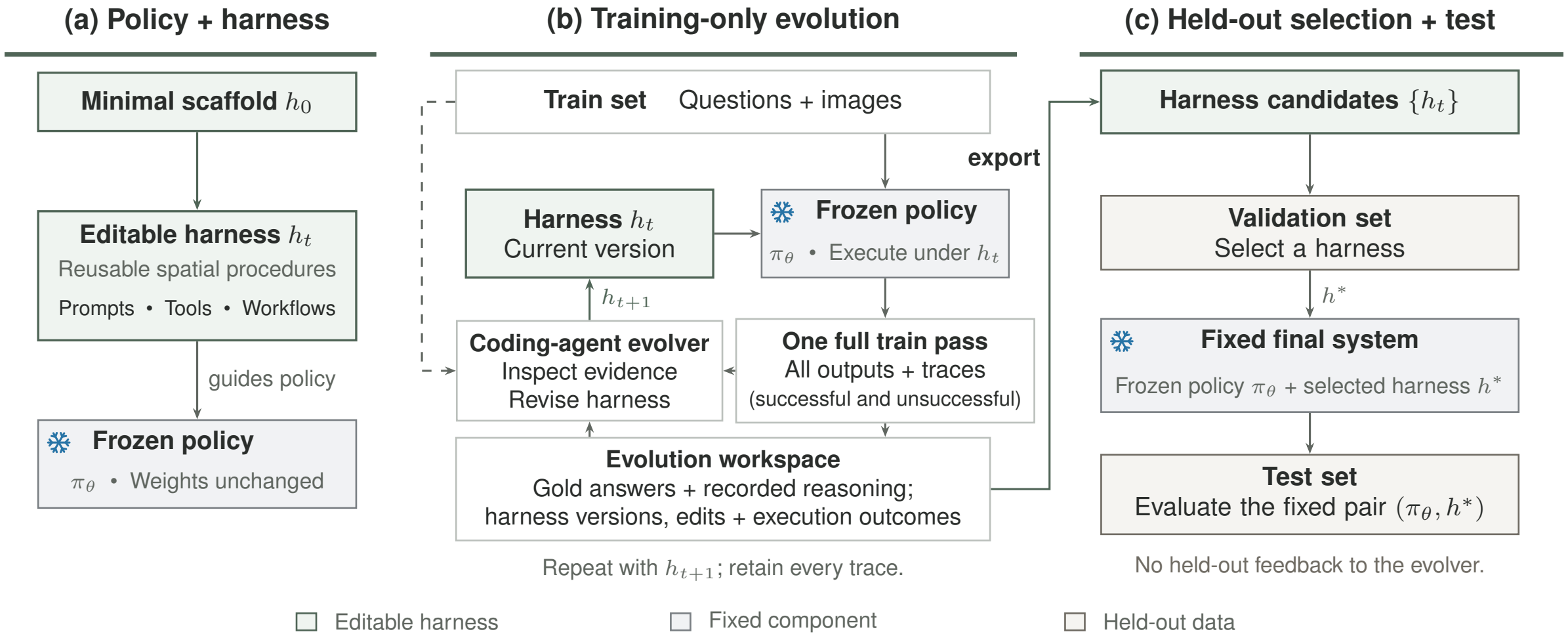
\begingroup
\makeatletter
\def\cvprsubsection{\@startsection{subsection}{2}{\z@}
    {-4pt plus -1pt minus -1pt}{4pt}{\elvbf}}
\makeatother
\setlength{\intextsep}{6pt plus 2pt minus 2pt}
\section{SpatialDarwin Framework}
\label{sec:method}

\Cref{fig:overview} summarizes the policy--harness system, training-only evolution loop, and held-out selection and evaluation.

\subsection{Policy and harness}
\label{sec:method_system}

SpatialDarwin separates the model that solves spatial tasks from the coding agent that modifies its execution environment.
Let $\pi_\theta$ denote the \emph{policy}, a VLM whose parameters $\theta$ stay frozen throughout evolution, and let $h_t$ denote the harness evaluated at iteration $t$.
The harness specifies the policy's prompts, tool surface, and workflows.
Given an input $x$, consisting of visual observations and a question, the policy runs under harness $h_t$ and produces an execution trajectory recording its reasoning, outputs, tool interactions, and execution results.
What we optimize is the reusable harness, not a task-specific answer or an update to $\theta$.
Evolution begins with a minimal seed harness $h_0$: a generic prompt plus each setting's starting tools and code access (\cref{sec:exp_conditions}), with no spatial procedure.
This ensures that measured gains come from evolution, not from enabling tools or code.

\subsection{Coding-agent evolver and data access}
\label{sec:method_evolver}

The \emph{evolver} is a coding agent that inspects execution evidence and edits the harness implementation (prompts, tool surface, and workflows); policy weights remain unchanged.
It has full filesystem access within the evolution workspace: training images and questions, reference answers, policy reasoning and outputs, and tool and execution traces.
It can also revisit previous harness versions, edits, and recorded outcomes, rather than relying on the latest score or a compressed failure summary, so each edit can draw on both successful and unsuccessful earlier attempts.

We use separate datasets $\mathcal{D}_{\mathrm{tr}}$, $\mathcal{D}_{\mathrm{val}}$, and $\mathcal{D}_{\mathrm{te}}$ for evolution, harness selection, and final evaluation.
The evolver sees only training data and its execution artifacts.
Validation and test inputs, labels, traces, and evaluation artifacts are outside its workspace, and validation-based selection supplies no feedback for later edits.
This protocol separates improvement on training data from held-out generalization.

\subsection{Evolution history and final artifact}
\label{sec:method_artifact}

At each iteration, we run the current policy--harness pair once on every training example, retaining all trajectories and correctness outcomes, including failures.
The coding agent inspects this evidence, the current harness, and the accumulated edit and execution history, then revises the permitted harness components.
The revised harness is used in the next iteration, while earlier versions and their outcomes stay available for later edits.
The final harness is the candidate with the highest held-out validation accuracy (ties broken toward the earliest iteration), selected without feedback to the evolver.
The selected pair is then fixed for evaluation, and test outcomes never influence evolution.
Algorithm~\ref{alg:harness-evolution} summarizes this procedure.

\begin{algorithm}[H]
    \captionsetup{font={small,rm}}
    \caption{Harness evolution and held-out selection}
    \label{alg:harness-evolution}
    \footnotesize\rmfamily
    \begin{algorithmic}[1]
        \Require Frozen policy $\pi_\theta$, seed $h_0$, $\mathcal{D}_{\mathrm{tr}}$, $\mathcal{D}_{\mathrm{val}}$, $T=10$
        \State $\mathcal{H} \gets [\,]$
        \For{$t=0,\ldots,T$}
            \State $\tau_t \gets \{\operatorname{Run}(\pi_\theta,h_t,x): x\in\mathcal{D}_{\mathrm{tr}}\}$
            \State $\mathcal{H}.\operatorname{append}((h_t,\tau_t))$ \Comment{Keep all traces}
            \If{$t<T$}
                \State $h_{t+1} \gets \operatorname{Evolver}(h_t,\tau_t,\mathcal{H})$ \Comment{Sees $\mathcal{D}_{\mathrm{tr}}$ only}
            \EndIf
        \EndFor
        \State $t^* \gets \operatorname*{arg\,max}_{t}\operatorname{Acc}(\pi_\theta,h_t;\mathcal{D}_{\mathrm{val}})$
        \State \Return $(\pi_\theta,h_{t^*})$ \Comment{Evaluate once on $\mathcal{D}_{\mathrm{te}}$}
    \end{algorithmic}
\end{algorithm}
\endgroup

\section{Experiments}
\label{sec:experiments}

We ask whether harness evolution improves a frozen policy beyond its initial capabilities, whether the resulting harnesses transfer without further adaptation, and how the evolver and policy choices affect these gains.

\subsection{Experimental setup}
\label{sec:exp_setup}

\vspace{1.5pt}
\noindent\textbf{Models and evolution.}\enspace
\label{sec:exp_configuration}
Our main configuration uses GPT-5.6 Sol as both evolver and policy; other experiments vary the models, as detailed in their sections.
The evolver runs through the GitHub Copilot coding-agent interface to inspect the evolution workspace and implement changes.
This coding-agent harness is distinct from the spatial reasoning harness being evolved: Copilot hosts the evolver, while the spatial reasoning harness defines the policy's execution environment.
We initialize evolution from a minimal seed harness (example in Appendix~\ref{sec:suppl_selected_harnesses}) and run all evolutions for 10 iterations.
We run three independent evolutions, select each run's highest-validation-accuracy harness, and evaluate it on the test set.
Reported test scores are the mean across these three harnesses.

\vspace{1.5pt}
\noindent\textbf{Datasets and harness selection criteria.}\enspace
\label{sec:exp_benchmarks}
\label{sec:exp_mmsi_splits}
We use MMSI-Bench~\cite{yang2026mmsibench} as the source benchmark for harness evolution, partitioning it into 100 training, 200 validation, and 700 test questions, keeping shared images and scene sources within one partition.
A small training set suffices for harness evolution~\cite{hu2025adas,zhang2025aflow,lee2026metaharness}, so most of the benchmark is held out for evaluation.
Training data guide harness edits, whereas validation only selects the final harness and provides no editing feedback.
The selected policy--harness pair is then fixed for evaluation, cleanly separating training gains from generalization.
To test out-of-distribution generalization, we evaluate on five unseen spatial reasoning benchmarks: MindCube Tiny~\cite{wang2026mindcube}, BLINK~\cite{fu2024blink}, ERQA~\cite{geminiroboticsteam2025gemini}, CV-Bench 3D~\cite{tong2024cambrian}, and SPAR-Bench-Tiny~\cite{zhang2025spar}.
Benchmark details are in Appendix~\ref{sec:suppl_eval_protocol}.

\vspace{1.5pt}
\noindent\textbf{Harness evolution settings.}\enspace
\label{sec:exp_conditions}
We study three settings that vary the editable harness components and the capabilities exposed to the policy:

\vspace{1.5pt}
\noindent\textbf{\textit{prompt-alone.}} The policy answers each question with one VLM call, without tools or code execution. The evolver edits only the prompt. This tests whether evolving prompt guidance alone improves spatial reasoning.

\vspace{1.5pt}
\noindent\textbf{\textit{prompt-and-tools.}} The seed provides starter tools \texttt{reconstruct}, \texttt{segment}, and \texttt{lift\_to\_3d}. The evolver may revise prompts, workflows, and the tool surface, including adding tools, but the policy has no general-purpose code execution. This tests whether evolution improves how the policy acquires and processes spatial evidence through tools.

\vspace{1.5pt}
\noindent\textbf{\textit{prompt + tools + code.}} The seed adds Python code execution to the same starter tools, and the evolver may jointly revise prompts, tools, and executable workflows that combine perception with code-based computation. This tests whether evolution can leverage both tool-based perception and code-based reasoning to enhance spatial understanding.

Each evolved harness is compared with its fixed, unevolved seed under the same policy, settings, and starting tool and code access, so gains measure harness evolution beyond simply enabling those capabilities.

\subsection{SpatialDarwin Main Findings}
\label{sec:exp_results}

\begin{table}[!t]
	\centering
	\footnotesize
	\setlength{\tabcolsep}{3pt}
	\caption{\textbf{Evolution improves performance in every harness setting.}
	Evolved harnesses outperform their seeds in overall accuracy across prompt-alone, prompt-and-tools, and prompt + tools + code settings.
	The largest gain is in prompt-alone (+7.67~pp), showing improvement even in the most constrained harness space.
	Results use a frozen GPT-5.6 Sol policy on 700 MMSI test questions.
	Scores are mean accuracy (\%) $\pm$ sample SD (pp) over three runs; $\Delta$ is the gain in mean accuracy (pp).}
	\label{tab:mmsi_policy_baseline}
	\begin{tabular*}{\linewidth}{@{\extracolsep{\fill}}lccc@{}}
		\toprule
		Setting & Seed & Evolved & $\Delta$ (pp) \\
		\midrule
		prompt-alone & $52.95\pm0.64$ & $60.62\pm1.51$ & \textcolor{green!40!black}{+7.67} \\
		prompt-and-tools & $62.24\pm0.58$ & $66.43\pm0.57$ & \textcolor{green!40!black}{+4.19} \\
		prompt + tools + code & $63.43\pm0.99$ & $69.29\pm0.65$ & \textcolor{green!40!black}{+5.86} \\
		\bottomrule
	\end{tabular*}
\end{table}

\vspace{1.5pt}
\noindent\textbf{Evolution improves performance in every harness setting.}\enspace
\label{sec:exp_mmsi_baseline}
We first evaluate evolution on the MMSI benchmark.
\Cref{tab:mmsi_policy_baseline} shows that evolution improves mean accuracy in all three settings.
The prompt-alone gain establishes that better language guidance helps even without additional perception - words alone buy +7.7pp. The highest overall accuracy is reached when language guidance, tool surface and code execution capabilities are jointly evolved.
Seed scores average three passes of one fixed harness, while evolved scores average three independently evolved, validation-selected harnesses; Appendix~\ref{sec:suppl_mmsi_runs} reports individual runs and trajectories.

\begin{table}[!t]
	\centering
	\footnotesize
	\setlength{\tabcolsep}{3pt}
	\renewcommand{\arraystretch}{1.0}
	\caption{\textbf{Evolution yields accurate and efficient harnesses.}
	Comparison with hand-designed harnesses and test-time compute using the same frozen GPT-5.6 Sol policy on 700 MMSI test questions.
	Our metrics are mean $\pm$ sample SD over three independent evolution runs.
	Tokens include provider-reported input and output usage.
	}
	\label{tab:mmsi_methods}
	\begin{tabular*}{\linewidth}{@{\extracolsep{\fill}}lccc@{}}
		\toprule
		Method
		& \shortstack{Overall\\accuracy (\%) {\large\boldmath$\uparrow$}}
		& \shortstack{Tokens/\\question {\large\boldmath$\downarrow$}}
		& \shortstack{Model calls/\\question {\large\boldmath$\downarrow$}} \\
		\midrule
		One VLM call & 52.95 & 4,343 & 1 \\
		TTC & 66.86 & 308,525 & 42.42 \\
		AlloSpatial~\cite{ruan2026allospatial} & 55.43 & 13,631 & 1.79 \\
		GCA~\cite{chen2026gca} & 56.43 & 137,878 & 14.30 \\
		MSSR~\cite{guo2026pursuing} & 56.43 & 57,093 & 13.41 \\
		SpatialClaw~\cite{cho2026spatialclaw} & 70.57 & 337,506 & 16.98 \\
		\shortstack[l]{SpatialClaw\\(reduced budget)} & 62.14 & 51,996 & 4.03 \\
		\midrule
		Ours (3-run mean) & $69.29 \pm 0.65$ & $27,379 \pm 1,746$ & $2.80 \pm 0.41$ \\
		\bottomrule
	\end{tabular*}
\end{table}
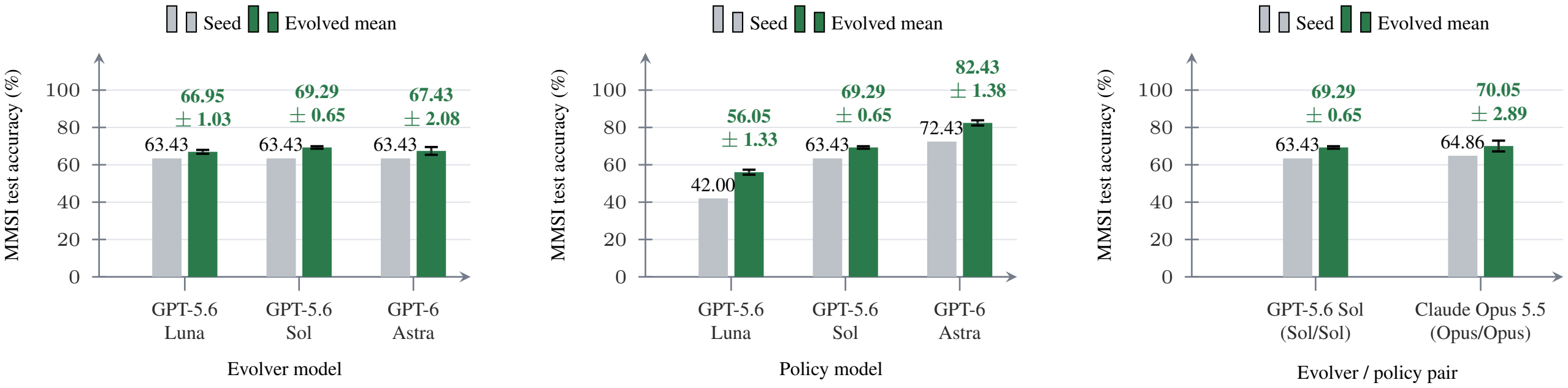
\begin{figure*}[!t]
    \centering
    \begingroup
\definecolor{choiceInk}{HTML}{2A2D2B}
\definecolor{choiceMuted}{HTML}{747B89}
\definecolor{choiceGrid}{HTML}{E3E5EB}
\definecolor{choiceSeed}{HTML}{BDC2C8}
\definecolor{choiceEvolved}{HTML}{2B7A4B}
\newcommand{\EvoModelChoicePlot}[3][]{%
    \pgfplotstableread[row sep=\\,col sep=space]{#3}\modelChoiceData
    \begin{tikzpicture}
        \begin{axis}[
            compat=1.18,
            width=\linewidth,height=4cm,
            font=\rmfamily\fontsize{6}{7.2}\selectfont,
            label style={font=\rmfamily\fontsize{6}{7.2}\selectfont},
            tick label style={font=\rmfamily\fontsize{6}{7.2}\selectfont,text=choiceInk},
            axis lines=left,
            axis line style={draw=choiceMuted,line width=.5pt},
            tick style={draw=choiceMuted,line width=.5pt},
            xmin=.25,xmax=3.5,ymin=0,ymax=120,
            xtick={1,2,3},
            xticklabels={{GPT-5.6\\Luna},{GPT-5.6\\Sol},{GPT-6\\Astra}},
            xticklabel style={align=center},
            ytick={0,20,40,60,80,100},
            ymajorgrids=true,grid style={draw=choiceGrid,line width=.4pt},
            xlabel={#2 model},ylabel={MMSI test accuracy (\%)},
            ybar=2pt,bar width=9pt,
            clip=false,
            legend style={draw=none,fill=none,at={(.5,1.02)},anchor=south,
                font=\rmfamily\fontsize{6}{7.2}\selectfont,legend columns=2},
            legend cell align=left,
            #1,
        ]
            \addplot[fill=choiceSeed,draw=none,
                nodes near coords={\pgfmathprintnumber[fixed,precision=2,zerofill,assume math mode=true]{\pgfplotspointmeta}},
                every node near coord/.append style={anchor=south,yshift=1pt,inner sep=1pt,
                    text=black,font=\rmfamily\fontsize{6}{7.2}\selectfont}]
                table[x=row,y=seed] {\modelChoiceData};
            \addlegendentry{Seed}
            \addplot[fill=choiceEvolved,draw=none,
                visualization depends on={\thisrow{sd} \as \choiceSD},
                nodes near coords={\pgfmathprintnumber[fixed,precision=2,zerofill,assume math mode=true]{\pgfplotspointmeta}\\$\pm\,$\pgfmathprintnumber[fixed,precision=2,zerofill,assume math mode=true]{\choiceSD}},
                every node near coord/.append style={anchor=south,align=center,yshift=6pt,inner sep=1pt,
                    text=choiceEvolved,font=\rmfamily\bfseries\fontsize{6}{7.2}\selectfont},
                error bars/.cd,y dir=both,y explicit,
                error bar style={draw=choiceInk,line width=.7pt},
                error mark options={rotate=90,mark size=2pt,line width=.7pt}]
                table[x=row,y=evolved,y error=sd] {\modelChoiceData};
            \addlegendentry{Evolved mean}
        \end{axis}
    \end{tikzpicture}%
}
\begin{minipage}[t]{0.32\textwidth}
    \centering
    \vspace{0pt}
    \EvoModelChoicePlot{Evolver}{
        row seed evolved sd\\
        1 63.43 66.95 1.03\\
        2 63.43 69.29 0.65\\
        3 63.43 67.43 2.08\\}
\end{minipage}\hfill
\begin{minipage}[t]{0.32\textwidth}
    \centering
    \vspace{0pt}
    \EvoModelChoicePlot{Policy}{
        row seed evolved sd\\
        1 42.00 56.05 1.33\\
        2 63.43 69.29 0.65\\
        3 72.43 82.43 1.38\\}
\end{minipage}\hfill
\begin{minipage}[t]{0.32\textwidth}
    \centering
    \vspace{0pt}
    \EvoModelChoicePlot[
        xmax=2.5,xtick={1,2},
        xticklabels={{GPT-5.6 Sol\\(Sol/Sol)},{Claude Opus 5.5\\(Opus/Opus)}},
        xlabel={Evolver / policy pair}
    ]{Family}{
        row seed evolved sd\\
        1 63.43 69.29 0.65\\
        2 64.86 70.05 2.89\\}
\end{minipage}
\endgroup
    \caption{\textbf{Effect of evolver and policy choice on harness evolution.}
    Left: evolver varied, policy fixed (GPT-5.6 Sol).
    Center: policy varied, evolver fixed (GPT-5.6 Sol).
    Right: same model as evolver and policy.
    Evolved results show mean accuracy (\%) $\pm$ sample SD (pp) across three independent evolution runs.}
    \label{fig:model-choices}
\end{figure*}

\begin{table}[!t]
\begingroup
    \centering
    \footnotesize
    \setlength{\tabcolsep}{3pt}
    \renewcommand{\arraystretch}{1.0}
    \caption{\textbf{Harnesses evolved on MMSI-Bench transfer zero-shot to unseen benchmarks.} $N$: number of questions; scores are accuracy (\%) and $\Delta$ the gain (pp) over corresponding seed harnesses.}
    \label{tab:benchmark_transfer}
    \begin{tabular*}{\linewidth}{@{\extracolsep{\fill}}lcccc@{}}
        \toprule
        Benchmark & $N$ & Seed & \shortstack{Transferred\\harness} & $\Delta$ (pp) \\
        \midrule
        \multicolumn{5}{c}{\textbf{prompt-alone harness transfer}} \\
        \midrule
        MindCube Tiny~\cite{wang2026mindcube} & 1,050 & 77.33 & 80.48 & \textcolor{green!40!black}{+3.14} \\
        BLINK~\cite{fu2024blink} & 1,901 & 78.27 & 83.85 & \textcolor{green!40!black}{+5.58} \\
        ERQA~\cite{geminiroboticsteam2025gemini} & 400 & 65.50 & 67.00 & \textcolor{green!40!black}{+1.50} \\
        CV-Bench 3D~\cite{tong2024cambrian} & 1,200 & 89.17 & 92.92 & \textcolor{green!40!black}{+3.75} \\
        SPAR-Bench-Tiny~\cite{zhang2025spar} & 1,000 & 57.70 & 58.75 & \textcolor{green!40!black}{+1.05} \\
        \midrule
        \multicolumn{5}{c}{\textbf{prompt + tools + code harness transfer}} \\
        \midrule
        MindCube Tiny~\cite{wang2026mindcube} & 1,050 & 83.43 & 86.95 & \textcolor{green!40!black}{+3.52} \\
        BLINK~\cite{fu2024blink} & 1,901 & 77.17 & 87.53 & \textcolor{green!40!black}{+10.36} \\
        ERQA~\cite{geminiroboticsteam2025gemini} & 400 & 65.25 & 69.50 & \textcolor{green!40!black}{+4.25} \\
        CV-Bench 3D~\cite{tong2024cambrian} & 1,200 & 83.50 & 93.75 & \textcolor{green!40!black}{+10.25} \\
        SPAR-Bench-Tiny~\cite{zhang2025spar} & 1,000 & 60.92 & 63.29 & \textcolor{green!40!black}{+2.37} \\
        \bottomrule
    \end{tabular*}
\endgroup

\end{table}
\begin{table}[!b]
    \centering
    \footnotesize
    \setlength{\tabcolsep}{4pt}
    \renewcommand{\arraystretch}{1.15}
    \caption{\textbf{Evolved harnesses transfer to unseen policies.}
    MMSI-Bench test accuracy (\%) for each policy's own seed harness and the highest-validation-scoring prompt + tools + code harness evolved with GPT-5.6 Sol.
    The evolved harness is transferred unchanged, without target-model evolution or selection.}
    \label{tab:tool_code_model_transfer}
    \begin{tabular*}{\linewidth}{@{\extracolsep{\fill}}lccc@{}}
        \toprule
        Policy model & Own seed & \shortstack{GPT-5.6 Sol\\evolved harness} & $\Delta$ (pp) \\
        \midrule
        Claude Haiku 5.5 & 50.14 & 52.71 & \textcolor{green!40!black}{+2.57} \\
        Claude Opus 5.5 & 64.86 & 68.29 & \textcolor{green!40!black}{+3.43} \\
        GPT-5.6 Luna & 42.00 & 58.14 & \textcolor{green!40!black}{+16.14} \\
        GPT-5.6 Terra & 45.29 & 55.71 & \textcolor{green!40!black}{+10.43} \\
        GPT-6 Astra & 72.43 & 84.43 & \textcolor{green!40!black}{+12.00} \\
        \bottomrule
    \end{tabular*}
\end{table}

\vspace{1.5pt}
\noindent\textbf{Evolution yields accurate and efficient harnesses.}\enspace
\label{sec:exp_prior_work}
\Cref{tab:mmsi_methods} compares our evolved prompt + tools + code harnesses, averaged over three independent evolution runs, with hand-designed harnesses AlloSpatial~\cite{ruan2026allospatial}, GCA~\cite{chen2026gca}, MSSR~\cite{guo2026pursuing}, and SpatialClaw~\cite{cho2026spatialclaw}, and with a test-time compute (TTC) baseline.
The TTC baseline asks whether spending more inference compute alone closes the gap~\cite{wang2026rethinkingevaluationharnessevolution}: it runs the corresponding prompt + tools + code seed harness 16 times per question and takes a majority vote.

Evolution yields harnesses that are both accurate and efficient.
They approach SpatialClaw's accuracy (69.3\%  vs.\ 70.6\%) with more than 12$\times$ fewer inference tokens (27k vs.\ 338k) and 2.8 rather than 17.0 policy-model calls per question (\cref{fig:combined-teaser}, right), and they outperform AlloSpatial, GCA, MSSR, and SpatialClaw's reduced-budget variant (3 agent steps instead of 30).
Sampling more does not substitute for evolution: TTC reaches 66.86\% using 309k tokens per question, while the evolved harnesses are 2.43~pp more accurate with about 11.3$\times$ fewer tokens on average.
Appendix~\ref{sec:suppl_eval_protocol} details the baselines and extends TTC comparisons across harness settings.

\vspace{1.5pt}
\noindent\textbf{Evolved harnesses transfer to unseen benchmarks and policies.}
\label{sec:exp_transfer}

\vspace{1.5pt}
\noindent\textbf{\textit{Zero-shot transfer to unseen benchmarks.}}\enspace
To test whether evolution produces reusable harnesses rather than gains confined to MMSI, we evaluate the highest-validation-scoring harness across three evolution runs for each of the prompt-alone and prompt + tools + code settings on five unseen spatial reasoning benchmarks.
Both improve on all five targets without target-specific evolution or selection (\cref{tab:benchmark_transfer}).

Simply enabling tools and code does not guarantee better performance. On BLINK and CV-Bench 3D, the tool-and-code seed scores 77.17\% and 83.50\%, below the prompt-alone seed’s 78.27\% and 89.17\%. After evolution, the full harness reaches 87.53\% and 93.75\%, gaining 10.36 and 10.25 pp over seed (\cref{tab:benchmark_transfer}). This reversal suggests that effective use of tools and code execution matters more than access alone.

\vspace{1.5pt}
\noindent\textbf{\textit{Zero-shot transfer to unseen policies.}}\enspace
\label{sec:exp_model_transfer}
We next fix the best-on-validation prompt + tools + code harness evolved with GPT-5.6 Sol and vary the policy (\cref{tab:tool_code_model_transfer}).
All five target models improve over their own seed references, including a 12~pp gain for the frontier GPT-6 Astra.
The Sol-evolved harness yields larger gains on other GPT policies than on Claude policies, suggesting that it transfers across model families but is more effective within its source family.

The best-on-validation harnesses for each harness setting are reproduced in Appendix~\ref{sec:suppl_selected_harnesses}.

\subsection{Additional Analyses}
\label{sec:discussion_results}

\paragraph{Evolution cost.}
\label{sec:evolution_cost}

Evolution is a one-time cost (\cref{tab:evolution_cost}), dominated by policy evaluations of candidate harnesses.
Ten iterations of prompt + tools + code evolution use about 27.8M training tokens, 59.4M validation tokens, and 4.95M evolver tokens, about 92M in total.
Compared with SpatialClaw, which reaches similar accuracy, the evolved harness saves about 310k tokens per question, so this cost is recovered after about 300 questions.

\begin{table}[!htbp]
	\centering
	\footnotesize
	\setlength{\tabcolsep}{3pt}
	\renewcommand{\arraystretch}{1.0}
	\vspace{-2.5pt}
	\caption{\textbf{Evolution cost per iteration.} Mean policy and evolver tokens for each harness setting, averaged over the evolution run of the main configuration (GPT-5.6 Sol as evolver and policy). Each iteration uses 100 training and 200 validation samples.}
	\label{tab:evolution_cost}
	\begin{tabular*}{\linewidth}{@{\extracolsep{\fill}}lccc@{}}
		\toprule
		Setting & \shortstack{Policy tokens\\(training)} & \shortstack{Policy tokens\\(validation)} & \shortstack{Evolver\\tokens} \\
		\midrule
		prompt-alone & 0.88M & 1.87M & 447k \\
		prompt-and-tools & 2.08M & 4.42M & 496k \\
		prompt + tools + code & 2.78M & 5.94M & 495k \\
		\bottomrule
	\end{tabular*}
	\vspace{-21.5pt}
\end{table}

\begin{table}[!t]
\begingroup
\centering
\footnotesize
\setlength{\tabcolsep}{2pt}
\renewcommand{\arraystretch}{1.0}
\captionsetup{position=top}
\caption{\textbf{Spatial reasoning strategies proposed by evolvers.} Cells show the \% of evolution iterations containing each strategy (\% of final validation-selected harnesses in parentheses). P: prompt-alone; P+T: prompt+tools; P+T+C: prompt + tools + code.}
\label{tab:harness-strategies}
\begin{tabular}{@{}p{1.5cm}p{3.65cm}ccc@{}}
\toprule
Strategy & Procedure & P & P+T & P+T+C \\
\midrule
\raggedright Reference and frame & \raggedright Fix the ordered reference--target relation and the relevant axes. & \begin{tabular}[t]{@{}c@{}}100\%\\(100\%)\end{tabular} & \begin{tabular}[t]{@{}c@{}}100\%\\(100\%)\end{tabular} & \begin{tabular}[t]{@{}c@{}}94.4\%\\(100\%)\end{tabular} \\
\addlinespace[2pt]
\raggedright Landmarks / topology & \raggedright Match distinctive landmarks or build a shared topological map. & \begin{tabular}[t]{@{}c@{}}96.7\%\\(100\%)\end{tabular} & \begin{tabular}[t]{@{}c@{}}80\%\\(100\%)\end{tabular} & \begin{tabular}[t]{@{}c@{}}93.3\%\\(100\%)\end{tabular} \\
\addlinespace[2pt]
\raggedright Scale / observability & \raggedright Require defensible scale transfer or recognize underdetermination. & \begin{tabular}[t]{@{}c@{}}90\%\\(100\%)\end{tabular} & \begin{tabular}[t]{@{}c@{}}100\%\\(100\%)\end{tabular} & \begin{tabular}[t]{@{}c@{}}75\%\\(77.8\%)\end{tabular} \\
\addlinespace[2pt]
\raggedright Motion separation & \raggedright Distinguish camera, object, and articulated-part motion. & \begin{tabular}[t]{@{}c@{}}100\%\\(100\%)\end{tabular} & \begin{tabular}[t]{@{}c@{}}100\%\\(100\%)\end{tabular} & \begin{tabular}[t]{@{}c@{}}95\%\\(100\%)\end{tabular} \\
\addlinespace[2pt]
\raggedright Alternative hypotheses & \raggedright Test an alternative or falsify an option-level spatial claim. & \begin{tabular}[t]{@{}c@{}}83.3\%\\(100\%)\end{tabular} & \begin{tabular}[t]{@{}c@{}}20\%\\(50\%)\end{tabular} & \begin{tabular}[t]{@{}c@{}}34.4\%\\(44.4\%)\end{tabular} \\
\addlinespace[2pt]
\raggedright Selective tool use & \raggedright Call tools for an unresolved fact rather than by default. & \begin{tabular}[t]{@{}c@{}}0\%\\(0\%)\end{tabular} & \begin{tabular}[t]{@{}c@{}}95\%\\(100\%)\end{tabular} & \begin{tabular}[t]{@{}c@{}}49.4\%\\(61.1\%)\end{tabular} \\
\addlinespace[2pt]
\raggedright Tool-evidence checks & \raggedright Treat estimated poses, depth, and masks as fallible evidence. & \begin{tabular}[t]{@{}c@{}}0\%\\(0\%)\end{tabular} & \begin{tabular}[t]{@{}c@{}}90\%\\(100\%)\end{tabular} & \begin{tabular}[t]{@{}c@{}}81.1\%\\(88.9\%)\end{tabular} \\
\addlinespace[2pt]
\raggedright Endpoints / outline & \raggedright Define the exact endpoints or complete requested outline. & \begin{tabular}[t]{@{}c@{}}90\%\\(100\%)\end{tabular} & \begin{tabular}[t]{@{}c@{}}100\%\\(100\%)\end{tabular} & \begin{tabular}[t]{@{}c@{}}71.1\%\\(77.8\%)\end{tabular} \\
\bottomrule
\end{tabular}
\endgroup

\vspace{-6pt}
\end{table}

\begin{figure*}[!t]
    \centering
    \includegraphics[trim={38.5bp 4bp 4bp 3.5bp},clip,width=0.85\textwidth]{\arxivroot/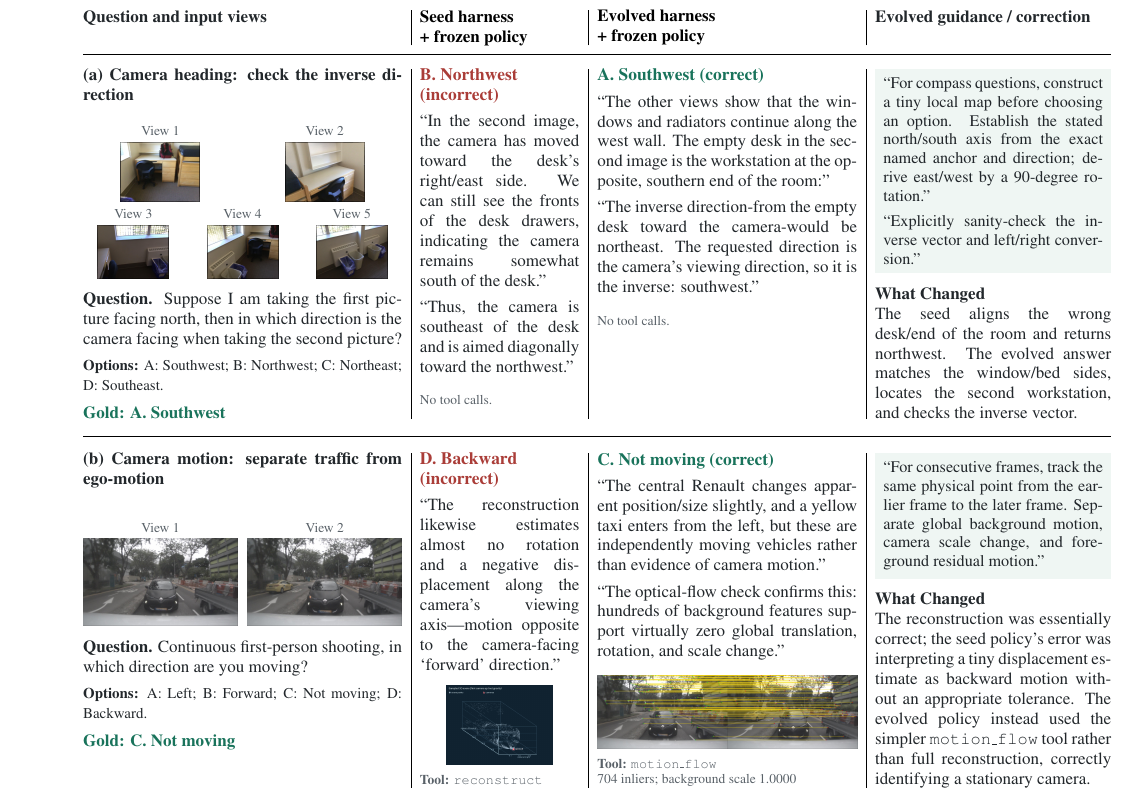}
    \caption{\textbf{Harness evolution corrects spatial reasoning with a frozen policy.}
    A minimal seed harness and an evolved harness are evaluated on spatial reasoning questions using the same frozen GPT-5.6 policy.
    (a) Camera-heading reasoning checks the inverse direction; (b) camera-motion reasoning uses an evolved optical-flow tool to separate traffic motion from ego-motion.
    The last column shows the guidance in the evolved harness most relevant to each example.}
    \label{fig:qualitative-teaser}
    \par\vspace{12pt}
    \input{\arxivroot/figures/5_guidance_failure}
\end{figure*}

\paragraph{Evolver and policy choices.}
\label{sec:exp_ablations}

We evolve three new harnesses for each model pair to separate the evolver and policy roles (\cref{fig:model-choices}).
All six configurations improve over their policy's seed.
The evolver does not need to be stronger than the policy (\cref{fig:model-choices}, left and right): same-model evolution (Sol/Sol, Opus/Opus) and a weaker evolver (Luna/Sol) all improve performance.
Evolved accuracy rises with policy strength across the tested models (\cref{fig:model-choices}, centre), but not with evolver strength: with the Sol policy fixed, Luna recovers most of Astra's gain, and Sol achieves a higher mean accuracy than the stronger Astra evolver.
This suggests that task-solving strength and harness-editing effectiveness need not increase together, consistent with Lin et al.~\cite{lin2026harnessupdatingharnessbenefit}, who report comparable gains from evolvers of different strengths.
Sol-evolved harnesses transferred zero-shot to Astra and Luna (+12.0, +16.1~pp; \cref{tab:tool_code_model_transfer}) have comparable observed accuracies to those of natively evolved ones (+10.0, +14.0~pp mean; +11.0, +15.6~pp best-of-3; \cref{fig:model-choices}), consistent with reusable guidance across the tested policies.
Appendix~\ref{sec:suppl_model_ablation_runs} gives all 18 runs.

\subsection{What does harness evolution discover?}
\label{sec:discussion}

\begin{table*}[!t]
\begingroup
\centering
\footnotesize
\setlength{\tabcolsep}{2pt}
\setlength{\aboverulesep}{0.3ex}
\setlength{\belowrulesep}{0.5ex}
\renewcommand{\arraystretch}{1.05}
\caption{\textbf{Evolved tools echo classical vision.}
Evolved tools retained in the final validation-selected harnesses, grouped by function, with classical analogues per group.
Declared roles come from the evolver's tool definitions.}
\label{tab:selected-harness-tools}
\begin{tabular}{@{}>{\raggedright\arraybackslash}p{0.11\textwidth}>{\raggedright\arraybackslash}p{0.30\textwidth}>{\raggedright\arraybackslash}p{0.34\textwidth}>{\raggedright\arraybackslash}p{\dimexpr0.25\textwidth-6\tabcolsep\relax}@{}}
\toprule
Group & Evolved tools & Declared role & Classical analogues \\
\midrule
Correspon\-dence & \texttt{match\_\allowbreak features} & SIFT across large view changes. & \multirow[t]{3}{\dimexpr0.25\textwidth-6\tabcolsep\relax}{SIFT~\cite{lowe2004distinctive}, ORB~\cite{rublee2011orb}, RANSAC~\cite{fischler1981random}, two-view geometry~\cite{hartley2004multiple}} \\
 & \texttt{analyze\_\allowbreak frame\_\allowbreak correspondences} & Robust frame matching and flow. & \\
 & \texttt{match\_\allowbreak views} & Matching and pose diagnostics. & \\
\midrule
Motion & \texttt{motion\_\allowbreak flow} & Checked flow; object residuals. & \multirow[t]{7}{\dimexpr0.25\textwidth-6\tabcolsep\relax}{Lucas--Kanade flow~\cite{lucas1981iterative}, SIFT~\cite{lowe2004distinctive}, RootSIFT~\cite{arandjelovic2012three}, RANSAC~\cite{fischler1981random}, epipolar geometry~\cite{hartley2004multiple}, homography compensation~\cite{hartley2004multiple}} \\
 & \texttt{analyze\_\allowbreak motion} & Guarded background/target flow. & \\
 & \texttt{motion\_\allowbreak correspondences} & Image flow, expansion, and region tracks. & \\
 & \texttt{analyze\_\allowbreak frame\_\allowbreak motion} & Background-compensated feature motion. & \\
 & \texttt{camera\_\allowbreak motion} & Reconstructed camera motion. & \\
 & \texttt{camera\_\allowbreak turns} & Chained rotations; parallax. & \\
 & \texttt{estimate\_\allowbreak camera\_\allowbreak motion} & CPU turn/translation diagnostics. & \\
\midrule
\multirow[t]{6}{0.11\textwidth}{Geometry\\\& layout} & \texttt{localize\_\allowbreak objects\_\allowbreak in\_\allowbreak 3d} & Batch segmentation and shared 3D lift. & \multirow[t]{6}{\dimexpr0.25\textwidth-6\tabcolsep\relax}{Coordinate transforms, vector projection, 3D back-projection, projective measurement~\cite{hartley2004multiple}} \\
 & \texttt{spatial\_\allowbreak components} & Signed components in a supplied frame. & \\
 & \texttt{horizontal\_\allowbreak relation} & 3D bearing; no geometry verification. & \\
 & \texttt{egocentric\_\allowbreak direction} & Deterministic observer-frame directions. & \\
 & \texttt{measure\_\allowbreak segments} & Pixel lengths and within-image ratios. & \\
 & \texttt{spatial\_\allowbreak layout} & Composite 3D scene layout. & \\
\midrule
Inspection & \texttt{crop\_\allowbreak zoom} & Magnified source pixels; no depth. & \multirow[t]{3}{\dimexpr0.25\textwidth-6\tabcolsep\relax}{Image cropping, resampling, side-by-side comparison~\cite{gonzalez2018digital}} \\
 & \texttt{inspect\_\allowbreak regions} & Labeled source-image crops. & \\
 & \texttt{crop\_\allowbreak compare} & Labeled image/crop panels. & \\
\bottomrule
\end{tabular}
\endgroup

\end{table*}

Having established the gains, we examine what harness evolution actually learns.
We audit all available evolution runs from the experiments reported above, spanning all three harness settings and evolver--policy pairs. We detect eight strategies with text-matching rules over each harness (Appendix~\ref{sec:suppl_harness_guidance}); presence indicates guidance, not use.

\vspace{1.5pt}
\noindent\textbf{A shared reasoning core.}\enspace
Across runs, evolvers converged on similar strategies (\cref{tab:harness-strategies}).
Reference-frame binding, landmark correspondence, and motion separation appear in all selected harnesses, while other strategies are less universal.
Tool-enabled runs often evolved guidance to invoke tools only when needed and to check their outputs rather than trust them blindly.
The recurring theme is to establish the entities, frame, and admissible evidence before answering.
Figures~\ref{fig:combined-teaser}, \ref{fig:qualitative-teaser} and~\ref{fig:guidance-failure} illustrate these strategies qualitatively.
Appendices~\ref{sec:suppl_case_studies} and~\ref{sec:suppl_compliance_failures} provide more examples.

\vspace{1.5pt}
\noindent\textbf{Tool surface evolution.}\enspace
Tool-equipped runs were seeded with three starter tools: \texttt{reconstruct}, \texttt{segment}, and \texttt{lift\_to\_3d}.
Across audited runs, evolvers expanded this initial tool surface, defining 28 new tools.
Those retained in final validation-selected harnesses are in \cref{tab:selected-harness-tools}, and the complete inventory is in Appendix~\ref{sec:suppl_harness_tools}.
Some tools add reliability diagnostics and guarded interpretations to existing spatial evidence: \texttt{motion\_flow} treats fitted scale changes within 2\% as ambiguous, and \texttt{analyze\_motion} suppresses object-motion residuals when background consensus is weak.
When code execution is available, evolvers sometimes use ad hoc Python instead of defining new tools.

\vspace{1.5pt}
\begingroup
\clubpenalty=10000
\noindent\textbf{Compositional tools and conditional workflows.}\enspace
Evolution learns both narrow operators and higher-level procedures.
Coordinate calculators such as \texttt{spatial\_components} make direction conversion deterministic after grounding but cannot verify the supplied geometry, \texttt{localize\_objects\_in\_3d} batches segmentation and lifting within one reconstruction, and \texttt{spatial\_layout} combines object localization, camera headings, bearings, and a top-down schematic.
Such compositional tools make shared coordinates and intermediate reuse part of the interface instead of requiring a new geometric primitive.
The selected Opus workflow also builds question-conditioned instructions: relation questions request \texttt{spatial\_layout} first, camera-motion questions recommend feature-based estimation, and an indeterminate answer option activates landmark, reference, and scale checks.
Evolution can thus select targeted diagnostics or a measurement-first workflow, not one universal strategy.
\par
\endgroup

This convergence plausibly reflects the VLM-based evolvers drawing on multi-view geometry and classical computer vision methods encountered during pretraining.
Harness evolution may therefore elicit and adapt existing knowledge into reusable procedures and tools, rather than invent the underlying methods from scratch.

\section{Limitations}
\label{sec:limitations}

To study what harness evolution adds to frontier models, we used the strongest policies available, where gains are hardest to obtain. These models are closed-source, so their pretraining data cannot be inspected. Source-disjoint train, validation and test splits prevent overlap within our experiments, but cannot rule out pretraining exposure.

\section{Conclusion}
\label{sec:conclusion}

SpatialDarwin shows that autonomously evolving a frozen policy’s harness improves spatial reasoning across prompt-alone, prompt-and-tools, and prompt + tools + code settings. Evolved harnesses converge on classical multi-view procedures, approach expert-designed accuracy with far fewer inference tokens, and retain their benefits on unseen benchmarks and policies. These findings motivate treating the harness as an adaptation target alongside model parameters. Because these gains come from a deliberately simple, general evolution setting, SpatialDarwin stands to benefit from future advances in harness evolution.
\FloatBarrier
\clearpage
\endgroup
\section*{LLM usage statement}

GitHub Copilot and Claude were used to edit and refine author-produced content, including the paper text, related work and citations, experimental design and analysis of results, and figures and diagrams.
Claude Code and GitHub Copilot were used to generate implementation code, which the authors reviewed, edited, or approved.

As part of the experimental method, GPT-5.6 Sol, Luna, and Terra, GPT-6 Astra, and Claude Opus 5.5 and Haiku 5.5 were used for policy inference and/or coding-agent harness evolution, as described in the paper.
No synthetic dataset examples or reference annotations were generated using LLMs.

The authors take full responsibility for all submitted content, regardless of any LLM or AI-tool use.
{
    \small
    \bibliographystyle{\arxivroot/ieeenat_fullname}
    \bibliography{\arxivroot/main}
}
\clearpage
\onecolumn
\renewcommand{\thepage}{S\arabic{page}}
\setcounter{page}{1}
\raggedbottom
\makeatletter
\setlength{\@fptop}{0pt}
\setlength{\@dblfptop}{0pt}
\makeatother
\begin{center}
	{\Large\bfseries\thetitle\par}
	\vspace{0.5em}
	{\Large Supplementary Material\par}
\end{center}
\appendix

\noindent
Appendix~\ref{sec:suppl_eval_protocol} covers policy settings, baselines, and benchmarks;
\ref{sec:suppl_mmsi_runs} reports individual MMSI runs and evolution trajectories;
\ref{sec:suppl_model_ablation_runs} reports evolver/policy ablations;
\ref{sec:suppl_harness_guidance} analyzes learned guidance;
\ref{sec:suppl_case_studies} and~\ref{sec:suppl_compliance_failures} show qualitative evolution examples and failure cases;
\ref{sec:suppl_harness_tools} analyzes evolved tools;
and~\ref{sec:suppl_selected_harnesses} gives the seed and evolved harnesses.

\section{Evaluation Protocol Details}
\label{sec:suppl_eval_protocol}

The shared evolution and selection procedure is described in \cref{sec:method,sec:exp_setup}.
Here we give additional details about implementation, execution settings, construction of the test-time compute baseline, and benchmark-specific scoring.

\subsection{Implementation Details}
\label{sec:suppl_implementation}

\paragraph{Starter tools and GPU service.}
Both tool-equipped seeds expose three model-selectable starter tools.
\texttt{reconstruct} uses Depth Anything 3 (DA3)~\cite{lin2025depthanything3} to estimate depth, shared-world 3D points, and camera poses from 2--8 images.
\texttt{segment} uses Segment Anything 3 (SAM3)~\cite{carion2025sam3} to produce prompted object masks.
\texttt{lift\_to\_3d} combines SAM3 masks with DA3 point maps to visualize object points relative to the cameras; it has no separate learned model and can reuse an existing reconstruction or request one when needed.
The code-equipped condition additionally exposes Python code execution for question-scoped computation.

DA3 and SAM3 run together on a single NVIDIA H200 GPU in a service on EC2, so the added GPU requirement is small.
The same GPU served multiple concurrent evaluations.
A host-side broker exposes the three tools as function schemas to the policy, checks the service catalog through \texttt{/tools}, and relays approved perception requests to \texttt{/call}.
The isolated candidate code cannot contact the GPU service directly.

\paragraph{Policy Execution.}
We use the Azure Responses API for the GPT policies (GPT-5.6 Luna, GPT-5.6 Sol, GPT-5.6 Terra, and GPT-6 Astra) and the Copilot SDK for the Claude policies.
For all policies, we request \texttt{reasoning.effort=high} and \texttt{max\_output\_tokens=16384}.
The token limit applies to each model request, not to an entire question, which may involve multiple requests.

\par\addvspace{\intextsep}
\noindent\begin{minipage}{\textwidth}
	\paragraph{Models and versions.}
	\Cref{tab:model_versions} lists the VLMs, requested model identifiers, and experimental roles.
	\par
	\captionsetup{type=table}
	\centering
	\small
	\setlength{\tabcolsep}{4pt}
	\renewcommand{\arraystretch}{1.1}
	\caption{Vision-language models used in evolution, baseline evaluations, and policy transfer.}
	\label{tab:model_versions}
	\begin{tabular*}{\textwidth}{@{\extracolsep{\fill}}lll@{}}
		\toprule
		Model & Requested identifier & Experimental roles \\
		\midrule
		GPT-5.6 Sol & \texttt{gpt-5.6-sol} & Main evolver and policy; baseline execution \\
		GPT-5.6 Luna & \texttt{gpt-5.6-luna} & Evolution ablations; policy transfer \\
		GPT-6 Astra & \texttt{gpt-6-astra} & Evolution ablations; policy transfer \\
		Claude Opus 5.5 & \texttt{claude-opus-5.5} & Evolution ablations; policy transfer \\
		GPT-5.6 Terra & \texttt{gpt-5.6-terra} & Policy transfer \\
		Claude Haiku 5.5 & \texttt{claude-haiku-5.5} & Policy transfer \\
		\bottomrule
	\end{tabular*}
\end{minipage}\par
\addvspace{\intextsep}

\subsection{Baselines}
\label{sec:suppl_baselines}

\Cref{tab:mmsi_methods} compares harness evolution with expert-designed harnesses and test-time compute (TTC).
For the expert-designed baselines, we run the authors' official implementations with GPT-5.6 Sol as the executing VLM, retaining each method's harness and tool workflow.
Reported accuracies are from our evaluations on the same 700 held-out MMSI questions, not scores copied from the original papers.
We present a category-wise breakdown of the \cref{tab:mmsi_methods} results in \cref{tab:mmsi_methods_extended}.
Compared to expert-designed harnesses and TTC, our evolved harnesses are competitive across categories.
\par\addvspace{\intextsep}
\noindent\begin{minipage}{\textwidth}
	\captionsetup{type=table}
	\centering
	\scriptsize
	\setlength{\tabcolsep}{1.5pt}
	\renewcommand{\arraystretch}{1.15}
	\caption{\textbf{Category-wise spatial reasoning results.}
	Breakdown on the same 700 MMSI test questions with GPT-5.6 Sol.
	Our results are averages over three independent evolution runs.
	\textbf{Bold}/\underline{underlined}: best/second-best distinct accuracy per column; ties share formatting.}
	\label{tab:mmsi_methods_extended}
	\resizebox{\textwidth}{!}{%
	\begin{tabular}{@{}c*{12}{c}|*{2}{c}@{}}
		\toprule
		& \multicolumn{6}{c}{Positional relationships}
		& \multicolumn{2}{c}{Attributes}
		& \multicolumn{2}{c}{Motion}
		& Reasoning & & & \\
		\cmidrule(lr){2-7}\cmidrule(lr){8-9}\cmidrule(lr){10-11}\cmidrule(lr){12-12}
		Method
		& \shortstack{Camera--\\camera\\($N=65$)}
		& \shortstack{Object--\\object\\($N=66$)}
		& \shortstack{Region--\\region\\($N=57$)}
		& \shortstack{Camera--\\object\\($N=60$)}
		& \shortstack{Object--\\region\\($N=59$)}
		& \shortstack{Camera--\\region\\($N=58$)}
		& \shortstack{Measurement\\($N=45$)}
		& \shortstack{Appearance\\($N=46$)}
		& \shortstack{Camera\\motion\\($N=52$)}
		& \shortstack{Object\\motion\\($N=53$)}
		& \shortstack{Multi-step\\reasoning\\($N=139$)}
		& \shortstack{\textbf{Overall}\\\textbf{accuracy}\\($N=700$)}
		& \shortstack{Tokens/\\question}
		& \shortstack{Model calls/\\question} \\
		\midrule
		One VLM call
		& 57.44 & 50.51 & 54.39 & 38.89 & 49.72 & 58.62
		& \textbf{77.04} & 39.86 & 60.90 & 42.77 & 53.96 & 52.95 & 4,343 & 1 \\
		\addlinespace
		TTC
		& 67.69 & 51.52 & \textbf{70.18} & 80.83 & 61.86 & \underline{74.14}
		& \underline{75.56} & 51.09 & 79.81 & 50.94 & \textbf{69.06} & 66.86 & 308,525 & 42.42 \\
		\addlinespace
		AlloSpatial~\cite{ruan2026allospatial}
		& 58.46 & 50.00 & 57.89 & 51.67 & 55.93 & 62.07
		& 73.33 & 47.83 & 51.92 & 43.40 & 56.83 & 55.43 & 13,631 & 1.79 \\
		\addlinespace
		GCA~\cite{chen2026gca}
		& 70.77 & 54.55 & 50.88 & 71.67 & 52.54 & 60.34
		& 48.89 & 45.65 & \underline{82.69} & 26.42 & 53.96 & 56.43 & 137,878 & 14.30 \\
		\addlinespace
		MSSR~\cite{guo2026pursuing}
		& 75.38 & 43.94 & 52.63 & 75.00 & 49.15 & 58.62
		& 44.44 & \textbf{67.39} & 78.85 & 24.53 & 53.24 & 56.43 & 57,093 & 13.41 \\
		\addlinespace
		SpatialClaw~\cite{cho2026spatialclaw}
		& \underline{76.92} & \textbf{65.15} & \textbf{70.18} & \textbf{85.00} & \underline{62.71} & \textbf{75.86}
		& \underline{75.56} & 50.00 & \underline{82.69} & \textbf{67.92} & 66.91 & \textbf{70.57} & 337,506 & 16.98 \\
		\addlinespace
		\shortstack{SpatialClaw\\(reduced budget)}
		& \textbf{78.46} & 57.58 & 59.65 & 55.00 & 57.63 & 68.97
		& 68.89 & 50.00 & 73.08 & 54.72 & 60.43 & 62.14 & 51,996 & 4.03 \\
		\midrule
		\shortstack{Ours (prompt-alone,\\average)}
		& 71.28 & 61.62 & 64.91 & 53.89 & 54.80 & 62.07
		& 73.33 & 43.48 & 67.31 & 53.46 & 59.95 & 60.62 & 8,501 & 1.00 \\
		\shortstack{Ours (prompt-and-tools,\\average)}
		& 67.69 & 60.10 & \underline{67.84} & 71.67 & \underline{62.71} & 70.11
		& 74.07 & \underline{56.52} & 77.56 & 57.23 & 66.19 & 66.43 & 20,839 & 2.01 \\
		\shortstack{Ours (prompt + tools + code,\\average)}
		& 71.28 & \underline{63.64} & 67.25 & \underline{82.78} & \textbf{63.28} & 72.41
		& \textbf{77.04} & 53.62 & \textbf{85.26} & \underline{61.01} & \underline{67.15} & \underline{69.29} & 27,379 & 2.80 \\
		\bottomrule
	\end{tabular}
	}
\end{minipage}\par
\par\addvspace{\intextsep}

\paragraph{One-call VLM.}
This baseline uses the frozen GPT-5.6 Sol policy to answer the original question from its input images in a single VLM call, without tools or code execution.
The prompt-alone seed remains fixed and receives no harness evolution.

\paragraph{AlloSpatial.}
AlloSpatial~\cite{ruan2026allospatial} converts egocentric observations into allocentric spatial representations through World2Mind, then combines geometric and semantic evidence to answer the question.
We use the official World2Mind-enabled inference pipeline with its spatial reasoning harness and up to ten tool turns.
We use its training-free inference path rather than train an AlloSpatial policy.

\paragraph{GCA.}
The Geometrically-Constrained Agent~\cite{chen2026gca} separates task formalization from constrained geometric computation, grounding spatial questions in explicit geometric quantities before solving them.
We run its official agent and MMSI evaluation code with the native scene-reasoning and computation tools, using GPT-5.6 Sol for its VLM calls.

\paragraph{MSSR.}
The Minimal Sufficient Spatial Reasoner~\cite{guo2026pursuing} uses a perception agent to collect 3D evidence and a reasoning agent to prune irrelevant information or request missing evidence before answering.
We run the official text-mode pipeline with VGGT reconstruction and a maximum of five perception--reasoning iterations.

\paragraph{SpatialClaw.}
SpatialClaw~\cite{cho2026spatialclaw} provides a stateful code-execution interface through which the policy acquires visual evidence and performs spatial computation.
We use the official native agent with a maximum of 30 agent steps.
The reduced-budget baseline uses the same implementation with a three-step limit, testing a shorter inference budget without changing the method's harness.

\paragraph{Test-time compute.}
\label{sec:suppl_seed_ttc}
The TTC baseline increases inference-time sampling without changing the seed harness.
For each question, we execute the fixed prompt + tools + code seed sixteen times and select the final option by majority vote.
Ties are broken uniformly at random among the most frequent options.
It therefore uses the same starting tool and code capabilities as our full-harness evolution condition, but no evolved prompts, tools, or workflows.

\begin{figure}[!ht]
    \centering
    \resizebox{\linewidth}{!}{\begingroup
\definecolor{ttcTotalInk}{HTML}{272B38}
\definecolor{ttcTotalMuted}{HTML}{747B89}
\definecolor{ttcTotalGrid}{HTML}{E3E5EB}
\definecolor{ttcTotalTools}{HTML}{9A7427}
\definecolor{ttcTotalCode}{HTML}{394774}
\begin{tikzpicture}
    \begin{axis}[
        compat=1.18,
        width=17cm,height=8.5cm,
        font=\rmfamily\fontsize{9}{11}\selectfont,
        label style={font=\rmfamily\fontsize{9}{11}\selectfont},
        tick label style={font=\rmfamily\fontsize{8}{10}\selectfont,text=ttcTotalInk},
        axis lines=left,
        axis line style={draw=ttcTotalMuted,line width=.5pt},
        tick style={draw=ttcTotalMuted,line width=.5pt},
        xmode=log,log basis x=10,
        xmin=3000,xmax=310000,ymin=50,ymax=73,
        xtick={5000,10000,30000,100000,300000},
        xticklabels={5k,10k,30k,100k,300k},
        ytick={50,55,60,65,70},
        minor x tick num=0,
        ymajorgrids=true,grid style={draw=ttcTotalGrid,line width=.4pt},
        xlabel={Total inference tokens / question (log scale)},
        ylabel={MMSI test accuracy (\%)},
        legend style={at={(.5,-.20)},anchor=north,draw=none,
            font=\rmfamily\fontsize{8}{10}\selectfont,
            /tikz/every even column/.append style={column sep=7pt}},
        legend columns=3,
        clip=false,
    ]
        \addplot[color=ttcTotalMuted,solid,line width=.9pt,mark=*,mark size=1.9pt]
            coordinates {(4343.446667,52.785714) (8686.893333,52.755571) (13030.340000,54.495286) (17373.786667,54.834071) (21717.233333,55.274929) (26060.680000,55.399643) (30404.126667,55.585357) (34747.573333,55.652214) (39091.020000,55.723643) (43434.466667,55.761786) (47777.913333,55.818929) (52121.360000,55.807357) (56464.806667,55.839571) (60808.253333,55.834643) (65151.700000,55.868429) (69495.146667,56.070071)};
        \addlegendentry{prompt-alone (seed)}
        \addplot[color=ttcTotalTools,solid,line width=.9pt,mark=*,mark size=1.9pt]
            coordinates {(17669.952381,62.669643) (35339.904762,62.694857) (53009.857143,65.170929) (70679.809524,65.568000) (88349.761905,66.251929) (106019.714286,66.390429) (123689.666667,66.636000) (141359.619048,66.715857) (159029.571429,66.751500) (176699.523810,66.817429) (194369.476190,66.767500) (212039.428571,66.781571) (229709.380952,66.721429) (247379.333333,66.787643) (265049.285714,66.807571) (282719.238095,67.001214)};
        \addlegendentry{prompt-and-tools (seed)}
        \addplot[color=ttcTotalCode,solid,line width=.9pt,mark=*,mark size=1.9pt]
            coordinates {(19282.819048,63.482143) (38565.638095,63.521429) (57848.457143,65.854000) (77131.276190,66.151786) (96414.095238,66.746929) (115696.914286,66.805929) (134979.733333,67.129000) (154262.552381,67.157643) (173545.371429,67.299500) (192828.190476,67.263143) (212111.009524,67.310571) (231393.828571,67.305786) (250676.647619,67.245214) (269959.466667,67.169786) (289242.285714,66.897214) (308525.104762,66.857571)};
        \addlegendentry{prompt + tools + code (seed)}
        \addplot[color=ttcTotalMuted,only marks,mark=diamond*,mark size=4pt,forget plot,
            error bars/.cd,y dir=both,y explicit,
            error bar style={line width=.85pt},
            error mark options={rotate=90,mark size=2.2pt,line width=.85pt}]
            coordinates {(8500.534286,60.619048) +- (0,1.514106)};
        \node[anchor=west,xshift=6pt,text=ttcTotalMuted,
            font=\rmfamily\bfseries\fontsize{8}{10}\selectfont]
            at (axis cs:8500.534286,60.619048) {60.62\%};
        \addplot[color=ttcTotalTools,only marks,mark=diamond*,mark size=4pt,forget plot,
            error bars/.cd,y dir=both,y explicit,
            error bar style={line width=.85pt},
            error mark options={rotate=90,mark size=2.2pt,line width=.85pt}]
            coordinates {(20838.802857,66.428571) +- (0,0.571429)};
        \node[anchor=north,yshift=-12pt,text=ttcTotalTools,
            font=\rmfamily\bfseries\fontsize{8}{10}\selectfont]
            at (axis cs:20838.802857,66.428571) {66.43\%};
        \addplot[color=ttcTotalCode,only marks,mark=diamond*,mark size=4pt,forget plot,
            error bars/.cd,y dir=both,y explicit,
            error bar style={line width=.85pt},
            error mark options={rotate=90,mark size=2.2pt,line width=.85pt}]
            coordinates {(27378.855000,69.285714) +- (0,0.654654)};
        \node[anchor=south,yshift=9pt,text=ttcTotalCode,
            font=\rmfamily\bfseries\fontsize{8}{10}\selectfont]
            at (axis cs:27378.855000,69.285714) {69.29\%};
        \node[anchor=north,yshift=-4pt,text=ttcTotalMuted,
            font=\rmfamily\fontsize{7}{9}\selectfont]
            at (axis cs:4343.446667,52.785714) {$k=1$};
        \node[anchor=north,yshift=-4pt,text=ttcTotalMuted,
            font=\rmfamily\fontsize{7}{9}\selectfont]
            at (axis cs:17373.786667,54.834071) {$k=4$};
        \node[anchor=north,yshift=-4pt,text=ttcTotalMuted,
            font=\rmfamily\fontsize{7}{9}\selectfont]
            at (axis cs:34747.573333,55.652214) {$k=8$};
        \node[anchor=north,yshift=-4pt,text=ttcTotalMuted,
            font=\rmfamily\fontsize{7}{9}\selectfont]
            at (axis cs:52121.360000,55.807357) {$k=12$};
        \node[anchor=north,yshift=-4pt,text=ttcTotalMuted,
            font=\rmfamily\fontsize{7}{9}\selectfont]
            at (axis cs:69495.146667,56.070071) {$k=16$};
        \addlegendimage{color=ttcTotalMuted,only marks,mark=diamond*,mark size=4pt}
        \addlegendentry{prompt-alone (evolved)}
        \addlegendimage{color=ttcTotalTools,only marks,mark=diamond*,mark size=4pt}
        \addlegendentry{prompt-and-tools (evolved)}
        \addlegendimage{color=ttcTotalCode,only marks,mark=diamond*,mark size=4pt}
        \addlegendentry{prompt + tools + code (evolved)}
    \end{axis}
\end{tikzpicture}
\endgroup}
    \caption{\textbf{Seed test-time compute versus evolved harnesses.}
    Circles show all seed budgets $k=1,\ldots,16$.
    Diamonds show evolved mean accuracy with $\pm$ sample SD over three runs.}
    \label{fig:seed-ttc-total}
\end{figure}
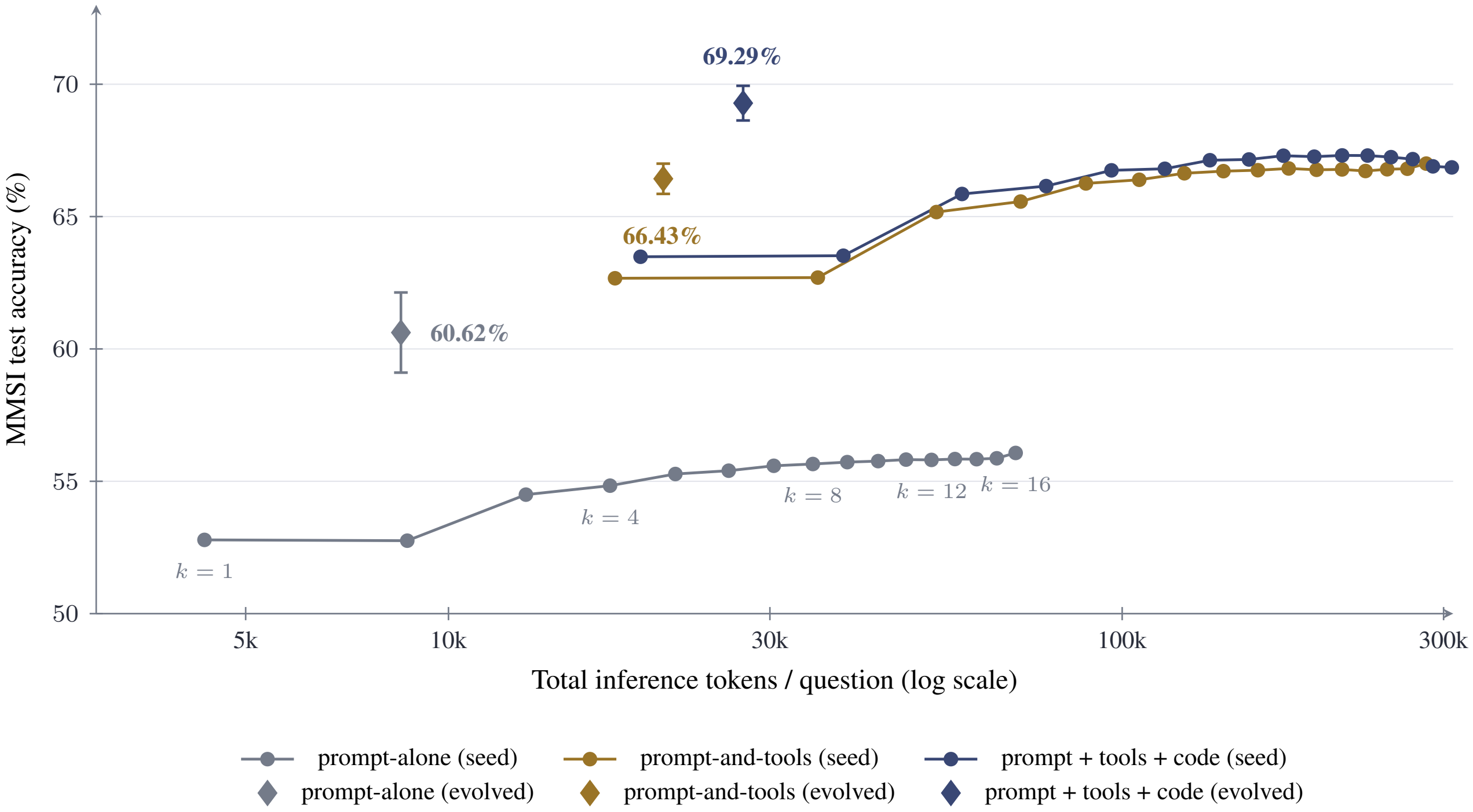

\Cref{fig:seed-ttc-total} extends this comparison to all three seed conditions and budgets $k=1,\ldots,16$.
From 16 independent seed-harness executions per question, we estimate accuracy at each budget $k$ by averaging majority-vote outcomes over 2,000 random size-$k$ subsets drawn without replacement, with uniform random tie-breaking.

\FloatBarrier

Across all three settings, evolved harnesses are more token-efficient than test-time compute (\cref{fig:seed-ttc-total}).
In prompt-and-tools, majority voting over the seed approximately matches the evolved accuracy (66.4\%), but only at roughly 5$\times$ more inference tokens (about 106k vs.\ 21k per question).
In prompt-alone and prompt + tools + code, seed TTC does not reach the evolved accuracy at any budget up to $k=16$, plateauing near 56\% and 67\% respectively, versus 60.6\% and 69.3\% for the evolved harnesses.

\subsubsection{Do more evolution iterations help?}
\label{sec:suppl_more_iterations}
Our main results use 10 evolution iterations. To test whether further evolution helps, we continue the prompt + tools + code evolution (Sol evolver, Sol policy) for 10 more iterations, 20 in total, using the same training, validation, and test splits and the same protocol. For each of the three independent runs, we select the checkpoint with the highest validation accuracy over iterations 0 to 20 (ties broken toward the earliest iteration) and evaluate it once on the 700 held-out MMSI test questions.

In all three runs, the selected checkpoint falls in iterations 11--20 (iterations 12, 16, and 19). \Cref{tab:extended-evolution} shows that the additional iterations improve accuracy. Mean test accuracy rises 1.5pp from 69.29 ($\pm$ 0.65)\% to 70.79 ($\pm$ 0.91)\%, compared to SpatialClaw at 70.57\%. The 20-iteration harnesses remain efficient, using 28,082 tokens and 2.96 model calls per question (vs.\ 27,379 and 2.80 at 10 iterations), about $12\times$ fewer tokens and $5.7\times$ fewer model calls than SpatialClaw. The gain from the additional 10 iterations is small next to the 5.9 pp gained from the seed to iteration 10, which suggests diminishing returns.

\begin{table}[!ht]
    \centering
    \small
    \setlength{\tabcolsep}{6pt}
    \renewcommand{\arraystretch}{1.1}
    \caption{\textbf{More evolution iterations modestly improve accuracy.}
    Prompt + tools + code harnesses evolved with a GPT-5.6 Sol evolver and policy, evaluated on the same 700 MMSI test questions.
    The 20-iteration setting continues each run for 10 additional iterations; both settings select the checkpoint with the highest validation accuracy.
    Our results are mean values across independent evolution runs.}
    \label{tab:extended-evolution}
    \begin{tabular}{lccc}
        \toprule
        Method & \shortstack{Test accuracy\\(\%) {\large\boldmath$\uparrow$}} & \shortstack{Tokens /\\question {\large\boldmath$\downarrow$}} & \shortstack{Model calls /\\question {\large\boldmath$\downarrow$}} \\
        \midrule
        SpatialClaw~\cite{cho2026spatialclaw} & 70.57 & 337,506 & 16.98 \\
        Ours (10 iterations) & 69.29 & 27,379 & 2.80 \\
        Ours (20 iterations) & \textbf{70.79} & 28,082 & 2.96 \\
        \bottomrule
    \end{tabular}
\end{table}

\FloatBarrier

\subsection{Benchmarks}
\label{sec:suppl_benchmarks}
This section describes the benchmarks used in our experiments, including their question types, evaluation subsets, and scoring rules.
\begin{itemize}[topsep=3pt,partopsep=0pt,itemsep=3pt,parsep=0pt,before={\clubpenalty=10000\widowpenalty=10000}]
	\item \textbf{MMSI-Bench}~\cite{yang2026mmsibench} evaluates multi-image spatial reasoning through multiple-choice questions in 11 categories: camera/object/region positional relationships, measurement, appearance, camera motion, object motion, and multi-step reasoning. We use 1,000 questions partitioned into 100 training, 200 validation, and 700 test questions, keeping shared images and scene sources within one partition. Training supports harness evolution, validation selects the final harness, and the reported test score is the percentage of correct answers over all 700 test questions.
	\item \textbf{MindCube Tiny}~\cite{wang2026mindcube} tests multiple-choice reasoning about multi-view spatial relations and changes in viewpoint, grouped into Among, Around, and Rotation questions. We use the 1,050-question TinyBench subset: 600 Among, 250 Around, and 200 Rotation questions. Answers are extracted with the benchmark's official answer extractor and scored by option accuracy, averaged over all questions.
	\item \textbf{BLINK}~\cite{fu2024blink} tests visual perception and reasoning across 14 categories, including relative depth, spatial relations, multi-view reasoning, object localization, counting, and visual or semantic correspondence. We use the labeled validation split, covering all 14 categories, because test-set labels are not publicly available.
	\item \textbf{ERQA}~\cite{geminiroboticsteam2025gemini} evaluates embodied reasoning from one or more images, including spatial, action, trajectory, state, task, multi-view, and pointing questions. We use the 400-question public-test set. Scores are the percentage of extracted options matching the reference answers.
	\item \textbf{CV-Bench 3D}~\cite{tong2024cambrian} uses two-option image questions about relative depth and object-to-object distance. We evaluate the full 1,200-question 3D subset, comprising 600 Depth and 600 Distance questions. Each answer is scored by whether the extracted option matches the reference; overall accuracy averages all 1,200 questions.
	\item \textbf{SPAR-Bench-Tiny}~\cite{zhang2025spar} covers camera motion, depth and distance estimation, object spatial relations, position matching, spatial imagination, and view-change inference, using both single-view and multi-view inputs. We use 1,000 questions, with 50 questions for each of 20 tasks. Multiple-choice tasks use option accuracy; numerical tasks use mean relative accuracy across 11 thresholds; view-change inference averages mean relative accuracy over five translation/rotation axes using the released metric. The reported score is 100 times the unweighted mean of the 20 task metrics.
\end{itemize}

\section{Individual MMSI Runs}
\label{sec:suppl_mmsi_runs}

\Cref{tab:mmsi_policy_baseline} showed that evolution improves performance in every harness setting.
Seed scores are the mean of three passes of one fixed harness, while evolved scores are the mean of three independently evolved, validation-selected harnesses.
\Cref{tab:mmsi_runs} reports all runs individually: for each of the three settings, the three test passes of the seed harness and the test results of the three independent evolved harnesses, with category-level accuracy.

\par\addvspace{\intextsep}
\noindent\begin{minipage}{\textwidth}
	\captionsetup{type=table}
	\centering
	\scriptsize
	\setlength{\tabcolsep}{2pt}
	\renewcommand{\arraystretch}{1.15}
	\caption{\textbf{Individual MMSI test results.}
	Three test passes of the seed harness and three independently evolved, validation-selected harnesses per setting, on the same 700 test questions.
	\textbf{Bold}: best; \underline{underlined}: second-best distinct value per condition and column.
	Averages show mean $\pm$ sample SD (pp) over three runs.}
	\label{tab:mmsi_runs}
		\begin{tabular}{@{}c*{12}{c}@{}}
		\toprule
		& \multicolumn{6}{c}{Positional relationships}
		& \multicolumn{2}{c}{Attributes}
		& \multicolumn{2}{c}{Motion}
		& Reasoning & \\
		\cmidrule(lr){2-7}\cmidrule(lr){8-9}\cmidrule(lr){10-11}\cmidrule(lr){12-12}
		Run / statistic
		& \shortstack{Camera--\\camera\\($N=65$)}
		& \shortstack{Object--\\object\\($N=66$)}
		& \shortstack{Region--\\region\\($N=57$)}
		& \shortstack{Camera--\\object\\($N=60$)}
		& \shortstack{Object--\\region\\($N=59$)}
		& \shortstack{Camera--\\region\\($N=58$)}
		& \shortstack{Measurement\\($N=45$)}
		& \shortstack{Appearance\\($N=46$)}
		& \shortstack{Camera\\motion\\($N=52$)}
		& \shortstack{Object\\motion\\($N=53$)}
		& \shortstack{Multi-step\\reasoning\\($N=139$)}
		& \shortstack{\textbf{Overall}\\($N=700$)} \\
		\midrule
			\multicolumn{13}{c}{\textit{Seed (prompt-alone)}} \\
		Pass 1
		& \textbf{63.08} & 42.42 & 52.63 & 35.00 & \underline{50.85} & \textbf{60.34}
		& \textbf{77.78} & \underline{39.13} & \underline{59.62} & \textbf{45.28} & 52.52 & 52.29 \\
		Pass 2
		& 53.85 & \underline{53.03} & \textbf{56.14} & \underline{40.00} & 44.07 & \textbf{60.34}
		& \underline{75.56} & 36.96 & \textbf{63.46} & \underline{41.51} & \textbf{56.12} & \underline{53.00} \\
		Pass 3
		& \underline{55.38} & \textbf{56.06} & \underline{54.39} & \textbf{41.67} & \textbf{54.24} & \underline{55.17}
		& \textbf{77.78} & \textbf{43.48} & \underline{59.62} & \underline{41.51} & \underline{53.24} & \textbf{53.57} \\
		\addlinespace
		Average
		& \shortstack{57.44\\$\pm4.95$}
		& \shortstack{50.51\\$\pm7.16$}
		& \shortstack{54.39\\$\pm1.75$}
		& \shortstack{38.89\\$\pm3.47$}
		& \shortstack{49.72\\$\pm5.18$}
		& \shortstack{58.62\\$\pm2.99$}
		& \shortstack{77.04\\$\pm1.28$}
		& \shortstack{39.86\\$\pm3.32$}
		& \shortstack{60.90\\$\pm2.22$}
		& \shortstack{42.77\\$\pm2.18$}
		& \shortstack{53.96\\$\pm1.90$}
		& \shortstack{52.95\\$\pm0.64$} \\
		\midrule
			\multicolumn{13}{c}{\textit{Evolved (prompt-alone)}} \\
		Run 1
		& 64.62 & \textbf{68.18} & \textbf{66.67} & \textbf{56.67} & \textbf{55.93} & 56.90
		& \textbf{77.78} & 41.30 & 63.46 & \textbf{56.60} & \textbf{60.43} & \underline{60.86} \\
		Run 2
		& \textbf{75.38} & \underline{60.61} & \underline{64.91} & \textbf{56.67} & \textbf{55.93} & \textbf{68.97}
		& 68.89 & \textbf{45.65} & \textbf{71.15} & \underline{52.83} & \textbf{60.43} & \textbf{62.00} \\
		Run 3
		& \underline{73.85} & 56.06 & 63.16 & \underline{48.33} & \underline{52.54} & \underline{60.34}
		& \underline{73.33} & \underline{43.48} & \underline{67.31} & 50.94 & \underline{58.99} & 59.00 \\
		\addlinespace
		Average
		& \shortstack{71.28\\$\pm5.82$}
		& \shortstack{61.62\\$\pm6.12$}
		& \shortstack{64.91\\$\pm1.75$}
		& \shortstack{53.89\\$\pm4.81$}
		& \shortstack{54.80\\$\pm1.96$}
		& \shortstack{62.07\\$\pm6.22$}
		& \shortstack{73.33\\$\pm4.44$}
		& \shortstack{43.48\\$\pm2.17$}
		& \shortstack{67.31\\$\pm3.85$}
		& \shortstack{53.46\\$\pm2.88$}
		& \shortstack{59.95\\$\pm0.83$}
		& \shortstack{60.62\\$\pm1.51$} \\
		\midrule
			\multicolumn{13}{c}{\textit{Seed (prompt-and-tools)}} \\
		Pass 1
		& \textbf{70.77} & \textbf{51.52} & \textbf{61.40} & \underline{78.33} & \textbf{64.41} & \textbf{72.41}
		& 62.22 & \underline{41.30} & \underline{69.23} & \textbf{47.17} & \underline{64.75} & \textbf{62.86} \\
		Pass 2
		& 64.62 & \underline{46.97} & \textbf{61.40} & \textbf{80.00} & \underline{57.63} & \underline{70.69}
		& \underline{66.67} & \textbf{43.48} & \underline{69.23} & \underline{43.40} & \textbf{66.19} & 61.71 \\
		Pass 3
		& \underline{67.69} & \underline{46.97} & \textbf{61.40} & 75.00 & \textbf{64.41} & 67.24
		& \textbf{68.89} & \textbf{43.48} & \textbf{73.08} & \textbf{47.17} & 64.03 & \underline{62.14} \\
		\addlinespace
		Average
		& \shortstack{67.69\\$\pm3.08$}
		& \shortstack{48.48\\$\pm2.62$}
		& \shortstack{61.40\\$\pm0.00$}
		& \shortstack{77.78\\$\pm2.55$}
		& \shortstack{62.15\\$\pm3.91$}
		& \shortstack{70.11\\$\pm2.63$}
		& \shortstack{65.93\\$\pm3.39$}
		& \shortstack{42.75\\$\pm1.26$}
		& \shortstack{70.51\\$\pm2.22$}
		& \shortstack{45.91\\$\pm2.18$}
		& \shortstack{64.99\\$\pm1.10$}
		& \shortstack{62.24\\$\pm0.58$} \\
		\midrule
			\multicolumn{13}{c}{\textit{Evolved (prompt-and-tools)}} \\
		Run 1
		& \underline{67.69} & \textbf{65.15} & \underline{66.67} & \underline{71.67} & \textbf{64.41} & \textbf{77.59}
		& \underline{71.11} & 52.17 & \underline{76.92} & 50.94 & 62.59 & 65.86 \\
		Run 2
		& \textbf{69.23} & 54.55 & \textbf{68.42} & \textbf{80.00} & \textbf{64.41} & \underline{67.24}
		& \textbf{75.56} & \underline{54.35} & 73.08 & \underline{54.72} & \textbf{70.50} & \textbf{67.00} \\
		Run 3
		& 66.15 & \underline{60.61} & \textbf{68.42} & 63.33 & \underline{59.32} & 65.52
		& \textbf{75.56} & \textbf{63.04} & \textbf{82.69} & \textbf{66.04} & \underline{65.47} & \underline{66.43} \\
		\addlinespace
		Average
		& \shortstack{67.69\\$\pm1.54$}
		& \shortstack{60.10\\$\pm5.32$}
		& \shortstack{67.84\\$\pm1.01$}
		& \shortstack{71.67\\$\pm8.33$}
		& \shortstack{62.71\\$\pm2.94$}
		& \shortstack{70.11\\$\pm6.53$}
		& \shortstack{74.07\\$\pm2.57$}
		& \shortstack{56.52\\$\pm5.75$}
		& \shortstack{77.56\\$\pm4.84$}
		& \shortstack{57.23\\$\pm7.86$}
		& \shortstack{66.19\\$\pm4.01$}
		& \shortstack{66.43\\$\pm0.57$} \\
		\midrule
			\multicolumn{13}{c}{\textit{Seed (prompt + tools + code)}} \\
		Pass 1
		& \textbf{67.69} & \textbf{56.06} & 57.89 & 76.67 & \underline{57.63} & \textbf{74.14}
		& \underline{68.89} & 43.48 & \textbf{76.92} & \underline{45.28} & \underline{63.31} & \underline{62.86} \\
		Pass 2
		& \underline{66.15} & 50.00 & \underline{61.40} & \underline{78.33} & \textbf{59.32} & 68.97
		& \textbf{75.56} & \textbf{50.00} & \underline{75.00} & \textbf{47.17} & 61.87 & \underline{62.86} \\
		Pass 3
		& 64.62 & \underline{54.55} & \textbf{68.42} & \textbf{81.67} & 55.93 & \underline{70.69}
		& \textbf{75.56} & \underline{47.83} & \underline{75.00} & \underline{45.28} & \textbf{66.91} & \textbf{64.57} \\
		\addlinespace
		Average
		& \shortstack{66.15\\$\pm1.54$}
		& \shortstack{53.54\\$\pm3.15$}
		& \shortstack{62.57\\$\pm5.36$}
		& \shortstack{78.89\\$\pm2.55$}
		& \shortstack{57.63\\$\pm1.69$}
		& \shortstack{71.26\\$\pm2.63$}
		& \shortstack{73.33\\$\pm3.85$}
		& \shortstack{47.10\\$\pm3.32$}
		& \shortstack{75.64\\$\pm1.11$}
		& \shortstack{45.91\\$\pm1.09$}
		& \shortstack{64.03\\$\pm2.59$}
		& \shortstack{63.43\\$\pm0.99$} \\
		\midrule
			\multicolumn{13}{c}{\textit{Evolved (prompt + tools + code)}} \\
		Run 1
		& \underline{72.31} & 59.09 & \textbf{70.18} & \textbf{86.67} & 59.32 & \textbf{72.41}
		& \underline{75.56} & \textbf{58.70} & \textbf{90.38} & 52.83 & \textbf{68.35} & \underline{69.43} \\
		Run 2
		& \textbf{73.85} & \underline{65.15} & \textbf{70.18} & 78.33 & \textbf{69.49} & \textbf{72.41}
		& 73.33 & \underline{52.17} & \underline{82.69} & \textbf{67.92} & 66.19 & \textbf{69.86} \\
		Run 3
		& 67.69 & \textbf{66.67} & \underline{61.40} & \underline{83.33} & \underline{61.02} & \textbf{72.41}
		& \textbf{82.22} & 50.00 & \underline{82.69} & \underline{62.26} & \underline{66.91} & 68.57 \\
		\addlinespace
		Average
		& \shortstack{71.28\\$\pm3.20$}
		& \shortstack{63.64\\$\pm4.01$}
		& \shortstack{67.25\\$\pm5.06$}
		& \shortstack{82.78\\$\pm4.19$}
		& \shortstack{63.28\\$\pm5.45$}
		& \shortstack{72.41\\$\pm0.00$}
		& \shortstack{77.04\\$\pm4.63$}
		& \shortstack{53.62\\$\pm4.53$}
		& \shortstack{85.26\\$\pm4.44$}
		& \shortstack{61.01\\$\pm7.63$}
		& \shortstack{67.15\\$\pm1.10$}
		& \shortstack{69.29\\$\pm0.65$} \\
		\bottomrule
	\end{tabular}
\end{minipage}\par
\par\addvspace{\intextsep}

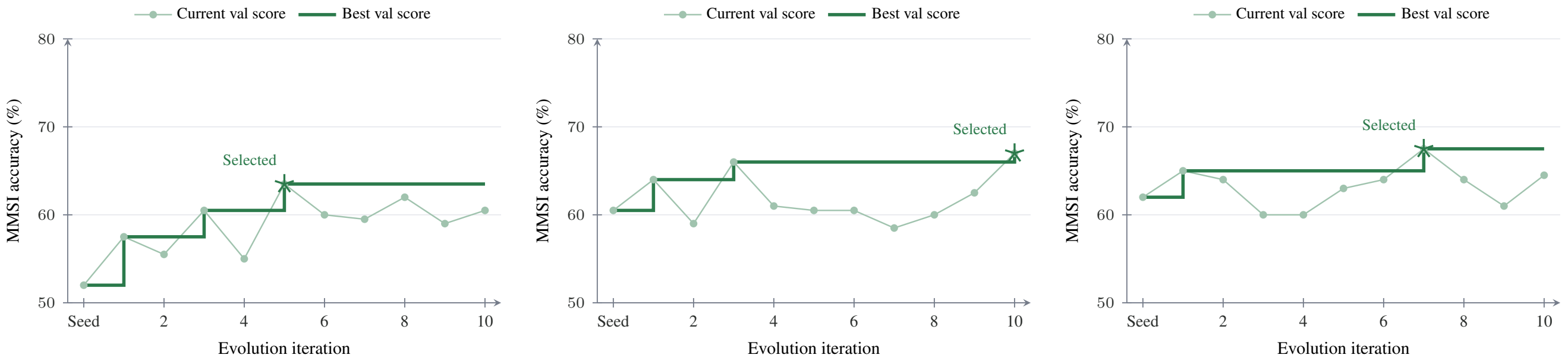
\begin{figure*}[!t]
    \centering
    \begingroup
\definecolor{trajectoryInk}{HTML}{2A2D2B}
\definecolor{trajectoryMuted}{HTML}{747B89}
\definecolor{trajectoryGrid}{HTML}{E3E5EB}
\definecolor{trajectoryValidation}{HTML}{2B7A4B}
\pgfplotstableread[row sep=\\,col sep=space]{
iteration prompt_train prompt_val prompt_val_best tools_train tools_val tools_val_best code_train code_val code_val_best\\
0 186 104 104 67 121 121 65 124 124\\
1 189 115 115 67 128 128 71 130 130\\
2 196 111 115 70 118 128 64 128 130\\
3 195 121 121 72 132 132 65 120 130\\
4 202 110 121 71 122 132 66 120 130\\
5 193 127 127 70 121 132 67 126 130\\
6 193 120 127 72 121 132 68 128 130\\
7 191 119 127 71 117 132 73 135 135\\
8 193 124 127 68 120 132 69 128 135\\
9 192 118 127 66 125 132 68 122 135\\
10 199 121 127 63 134 134 77 129 135\\
}\trajectoryData
\newcommand{\EvoTrajectoryPlot}[3]{%
    \begin{tikzpicture}
        \begin{axis}[
            compat=1.18,
            width=8.5cm,height=5.8cm,
            font=\rmfamily\fontsize{8}{9.5}\selectfont,
            label style={font=\rmfamily\fontsize{8}{9.5}\selectfont},
            tick label style={font=\rmfamily\fontsize{7.5}{9}\selectfont,text=trajectoryInk},
            axis lines=left,
            axis line style={draw=trajectoryMuted,line width=.5pt},
            tick style={draw=trajectoryMuted,line width=.5pt},
            xmin=-.4,xmax=10.4,ymin=50,ymax=80,
            xtick={0,2,4,6,8,10},xticklabels={Seed,2,4,6,8,10},ytick={50,60,70,80},
            ymajorgrids=true,grid style={draw=trajectoryGrid,line width=.4pt},
            xlabel={Evolution iteration},
            ylabel={MMSI accuracy (\%)},
            unbounded coords=jump,
            legend style={draw=none,fill=none,at={(.5,1.03)},anchor=south,
                font=\rmfamily\fontsize{7.2}{8.5}\selectfont,legend columns=2,
                /tikz/every even column/.append style={column sep=3pt}},
            legend cell align=left,
        ]
            \addplot[color=trajectoryValidation!45!white,line width=.65pt,
                mark=*,mark size=1.4pt]
                table[x=iteration,y expr=100*\thisrow{#1}/200] {\trajectoryData};
            \addlegendentry{Current val score}
            \addplot[color=trajectoryValidation,line width=1.5pt,const plot,
                mark=none]
                table[x=iteration,y expr=100*\thisrow{#1_best}/200] {\trajectoryData};
            \addlegendentry{Best val score}
            \addplot[only marks,color=trajectoryValidation,mark=star,
                mark size=4.5pt,mark options={solid,fill=trajectoryValidation,
                    draw=trajectoryValidation,line width=.9pt},forget plot]
                coordinates {(#2,{100*#3/200})};
            \node[anchor=south east,font=\rmfamily\fontsize{7.2}{8.5}\selectfont,
                text=trajectoryValidation,yshift=5pt]
                at (axis cs:#2,{100*#3/200}) {Selected};
        \end{axis}
    \end{tikzpicture}%
}
\begin{minipage}[t]{0.32\textwidth}
    \centering
    \vspace{0pt}
    \resizebox{\linewidth}{!}{\EvoTrajectoryPlot{prompt_val}{5}{127}}
    \par\vspace{3pt}
    {\footnotesize\textbf{(a) prompt-alone}\par}
\end{minipage}\hfill
\begin{minipage}[t]{0.32\textwidth}
    \centering
    \vspace{0pt}
    \resizebox{\linewidth}{!}{\EvoTrajectoryPlot{tools_val}{10}{134}}
    \par\vspace{3pt}
    {\footnotesize\textbf{(b) prompt-and-tools}\par}
\end{minipage}\hfill
\begin{minipage}[t]{0.32\textwidth}
    \centering
    \vspace{0pt}
    \resizebox{\linewidth}{!}{\EvoTrajectoryPlot{code_val}{7}{135}}
    \par\vspace{3pt}
    {\footnotesize\textbf{(c) prompt + tools + code}\par}
\end{minipage}
\endgroup
    \caption{\textbf{Evolution trajectories across the three harness settings.}
    Thin light-green lines show validation
    accuracy, and thick dark-green steps show the best validation accuracy so far
    from the seed (iteration 0) through iteration 10.
    Stars mark the validation-selected iterations.}
    \label{fig:evolution-trajectories}
\end{figure*}

Category-level results in \cref{tab:mmsi_runs} show gains in relational and motion reasoning.
Prompt-alone evolution raises mean camera--object accuracy from 38.89\% to 53.89\%.
With tools and code, object-motion accuracy increases from 45.91\% to 61.01\%, and camera-motion accuracy from 75.64\% to 85.26\%.
These patterns are consistent with the recurring reference-frame and motion-separation guidance examined in Sec.~\ref{sec:discussion}.
\Cref{fig:evolution-trajectories} shows evolution trajectories for each harness setting.

\FloatBarrier

\section{Individual Evolver/Policy Evolution Runs}
\label{sec:suppl_model_ablation_runs}
\label{sec:suppl_opus_runs}

\Cref{tab:model_ablation_runs} reports all 18 independent evolutions summarized in \cref{fig:model-choices}, using the prompt + tools + code setting.
Each run selects its harness on 200 validation questions before evaluation on the same 700 MMSI test questions.
Sol, Luna, and Astra denote GPT-5.6 Sol, GPT-5.6 Luna, and GPT-6 Astra; Opus denotes Claude Opus 5.5.
The Sol-evolver/Sol-policy runs are reused from the main configuration results, not rerun for this comparison.

\begin{table}[!ht]
	\centering
	\small
	\setlength{\tabcolsep}{6pt}
	\renewcommand{\arraystretch}{1.1}
	\caption{Individual evolution runs for every configuration in \cref{fig:model-choices}.
	Each row reports test accuracy (\%) for three validation-selected harnesses and their three-run mean $\pm$ sample SD (pp), computed from unrounded test accuracies.
	Test evaluation uses 700 questions.}
	\label{tab:model_ablation_runs}
	\label{tab:opus_evolution_runs}
	\begin{tabular}{llcccc}
		\toprule
		Evolver & Policy & Run 1 & Run 2 & Run 3 & Mean $\pm$ SD \\
		\midrule
		Sol & Sol & 69.43 & 69.86 & 68.57 & $69.29 \pm 0.65$ \\
		Opus & Opus & 67.43 & 69.57 & 73.14 & $70.05 \pm 2.89$ \\
		Astra & Sol & 67.57 & 69.43 & 65.29 & $67.43 \pm 2.08$ \\
		Luna & Sol & 66.29 & 68.14 & 66.43 & $66.95 \pm 1.03$ \\
		Sol & Astra & 83.43 & 80.86 & 83.00 & $82.43 \pm 1.38$ \\
		Sol & Luna & 55.43 & 57.57 & 55.14 & $56.05 \pm 1.33$ \\
		\bottomrule
	\end{tabular}
\end{table}

\FloatBarrier
\section{Spatial reasoning strategies proposed by evolvers}
\label{sec:suppl_harness_guidance}

\paragraph{Audit procedure.}
We used GitHub Copilot to help inspect the saved harnesses and execution records and to identify recurring strategies.
We then counted each strategy by applying eight text-matching rules to the instruction strings extracted from each harness, including conditional guidance.
We reviewed the audit scripts and spot-checked the matches against the retained excerpts.
\Cref{tab:harness-strategies-models} expands the condition-level summary in \cref{tab:harness-strategies} into the individual evolver--policy pairs.
Checkpoint percentages count post-seed iterations containing a matched instruction; selected-harness percentages count validation-selected artifacts retaining it.

\begin{table}[!ht]
\centering
\footnotesize
\setlength{\tabcolsep}{2pt}
\renewcommand{\arraystretch}{1.2}
\caption{\textbf{Spatial reasoning strategies proposed by evolvers.} Cells show the \% of evolution iterations containing each strategy (\% of final validation-selected harnesses in parentheses). Pair order is evolver--policy. P: prompt-alone; P+T: prompt+tools; P+T+C: prompt + tools + code.}
\label{tab:harness-strategies-models}
\begin{tabular}{>{\raggedright\arraybackslash}p{2.6cm}>{\raggedright\arraybackslash}p{3.8cm}cccccccc}
\toprule
Strategy & Procedure & \shortstack{Sol--Sol\\P} & \shortstack{Sol--Sol\\P+T} & \shortstack{Sol--Sol\\P+T+C} & \shortstack{Luna--Sol\\P+T+C} & \shortstack{Sol--Luna\\P+T+C} & \shortstack{Astra--Sol\\P+T+C} & \shortstack{Sol--Astra\\P+T+C} & \shortstack{Opus--Opus\\P+T+C} \\
\midrule
Reference and frame & Fix the ordered reference--target relation and the relevant axes. & \shortstack{100\%\\(100\%)} & \shortstack{100\%\\(100\%)} & \shortstack{73.3\%\\(100\%)} & \shortstack{96.7\%\\(100\%)} & \shortstack{100\%\\(100\%)} & \shortstack{100\%\\(100\%)} & \shortstack{100\%\\(100\%)} & \shortstack{96.7\%\\(100\%)} \\
Landmarks / topology & Match distinctive landmarks or build a shared topological map. & \shortstack{96.7\%\\(100\%)} & \shortstack{80\%\\(100\%)} & \shortstack{73.3\%\\(100\%)} & \shortstack{93.3\%\\(100\%)} & \shortstack{93.3\%\\(100\%)} & \shortstack{100\%\\(100\%)} & \shortstack{100\%\\(100\%)} & \shortstack{100\%\\(100\%)} \\
Scale / observability & Require defensible scale transfer or recognize underdetermination. & \shortstack{90\%\\(100\%)} & \shortstack{100\%\\(100\%)} & \shortstack{66.7\%\\(100\%)} & \shortstack{90\%\\(100\%)} & \shortstack{93.3\%\\(100\%)} & \shortstack{96.7\%\\(66.7\%)} & \shortstack{66.7\%\\(66.7\%)} & \shortstack{36.7\%\\(33.3\%)} \\
Motion separation & Distinguish camera, object, and articulated-part motion. & \shortstack{100\%\\(100\%)} & \shortstack{100\%\\(100\%)} & \shortstack{70\%\\(100\%)} & \shortstack{100\%\\(100\%)} & \shortstack{100\%\\(100\%)} & \shortstack{100\%\\(100\%)} & \shortstack{100\%\\(100\%)} & \shortstack{100\%\\(100\%)} \\
Alternative hypotheses & Test an alternative or falsify an option-level spatial claim. & \shortstack{83.3\%\\(100\%)} & \shortstack{20\%\\(50\%)} & \shortstack{36.7\%\\(100\%)} & \shortstack{0\%\\(0\%)} & \shortstack{56.7\%\\(66.7\%)} & \shortstack{50\%\\(33.3\%)} & \shortstack{60\%\\(66.7\%)} & \shortstack{3.3\%\\(0\%)} \\
Selective tool use & Call tools for an unresolved fact rather than by default. & \shortstack{0\%\\(0\%)} & \shortstack{95\%\\(100\%)} & \shortstack{66.7\%\\(100\%)} & \shortstack{26.7\%\\(33.3\%)} & \shortstack{66.7\%\\(66.7\%)} & \shortstack{70\%\\(100\%)} & \shortstack{66.7\%\\(66.7\%)} & \shortstack{0\%\\(0\%)} \\
Tool-evidence checks & Treat estimated poses, depth, and masks as fallible evidence. & \shortstack{0\%\\(0\%)} & \shortstack{90\%\\(100\%)} & \shortstack{80\%\\(100\%)} & \shortstack{96.7\%\\(100\%)} & \shortstack{100\%\\(100\%)} & \shortstack{100\%\\(100\%)} & \shortstack{80\%\\(100\%)} & \shortstack{30\%\\(33.3\%)} \\
Endpoints / outline & Define the exact endpoints or complete requested outline. & \shortstack{90\%\\(100\%)} & \shortstack{100\%\\(100\%)} & \shortstack{73.3\%\\(100\%)} & \shortstack{100\%\\(100\%)} & \shortstack{56.7\%\\(66.7\%)} & \shortstack{100\%\\(100\%)} & \shortstack{96.7\%\\(100\%)} & \shortstack{0\%\\(0\%)} \\
\bottomrule
\end{tabular}
\end{table}

\FloatBarrier

\section{Qualitative Examples}
\label{sec:suppl_case_studies}

Here we provide additional qualitative examples expanding on \cref{fig:qualitative-teaser} in the main text.

\begingroup
\definecolor{compactCaseInk}{HTML}{22272B}
\definecolor{compactCaseMuted}{HTML}{596168}
\definecolor{compactCaseBad}{HTML}{AA3D38}
\definecolor{compactCaseGood}{HTML}{19735B}
\definecolor{compactCaseFill}{HTML}{EFF6F3}
\newcommand{\compactcasecell}[2]{%
    \begin{minipage}[t]{#1\textwidth}
        \vspace{0pt}\color{compactCaseInk}\raggedright #2
    \end{minipage}%
}
\newcommand{\compactcaseviews}[2]{%
    \par\smallskip
    \ifnum#2<3\def\compactcaseviewwidth{0.485}\else\def\compactcaseviewwidth{0.315}\fi
    \foreach \view in {1,...,#2}{%
        \begin{minipage}[t]{\compactcaseviewwidth\linewidth}
            \centering
            {\scriptsize\color{compactCaseMuted}View \view}\par
            \includegraphics[width=\linewidth,height=2.5cm,keepaspectratio]{\arxivroot/figures/case_studies/#1_source0\view.jpg}
        \end{minipage}%
        \ifnum\view=3\par\smallskip\else\hfill\fi
    }%
    \par\smallskip
}
\newcommand{\compactcaseanswer}[2]{%
    {\color{#1}\bfseries #2}\par\smallskip
}
\newcommand{\compactcaseoptions}[4]{%
    \par\smallskip{\textbf{Options:} A: #1; B: #2; C: #3; D: #4.\par}%
}
\newcommand{\compactcaseguidance}[1]{%
    \colorbox{compactCaseFill}{%
        \parbox{\dimexpr\linewidth-2\fboxsep\relax}{\raggedright #1}%
    }%
}
\newcommand{\compactcaserow}[6]{%
    \compactcasecell{.60}{\textbf{#1}#2\textbf{Question.} #3}
    &
    \compactcasecell{.10}{#4}
    &
    \compactcasecell{.115}{#5}
    &
    \compactcasecell{.12}{\compactcaseguidance{#6}}
    \\
}
\newcommand{\compactcaseseparator}{\noalign{\vskip3pt\hrule height .3pt\vskip3pt}}
\newenvironment{compactcasefigure}[2]{%
    \begin{figure}[!ht]
        \centering
        \footnotesize
        \setlength{\parindent}{0pt}
        \setlength{\parskip}{0pt}
        \setlength{\fboxsep}{3pt}
        \renewcommand{\arraystretch}{0}
        \def\compactcasecaption{#1}
        \def\compactcaselabel{#2}
        \begin{tabular}{@{}l@{\hspace{.009\textwidth}}|@{\hspace{.009\textwidth}}l@{\hspace{.009\textwidth}}|@{\hspace{.009\textwidth}}l@{\hspace{.009\textwidth}}|@{\hspace{.009\textwidth}}l@{}}
            \compactcasecell{.60}{\textbf{Question and input views}}
            &
            \compactcasecell{.10}{\textbf{Seed harness}}
            &
            \compactcasecell{.115}{\textbf{Evolved harness}}
            &
            \compactcasecell{.12}{\textbf{Evolved guidance}}
            \\
            \compactcaseseparator
}{%
        \end{tabular}
        \expandafter\caption\expandafter{\compactcasecaption}
        \label{\compactcaselabel}
    \end{figure}
}

\begin{compactcasefigure}
    {\textbf{Additional qualitative examples.}
    Seed and evolved harnesses use the same frozen GPT 5.6 policy.}
    {fig:suppl-compact-cases-1}
    \compactcaserow{(a) Occupy the seated observer's frame}
        {\compactcaseviews{code-r01_q741_edit07}{2}}
        {Where are the picture frames in View 2 relative to someone seated on the sofa in View 1?
        \compactcaseoptions{Back left}{Directly to the left}{Directly behind}{Back right}}
        {\compactcaseanswer{compactCaseBad}{D. Back right (incorrect)}
        Accepts the wrong left/right relation from the reconstructed layout.}
        {\compactcaseanswer{compactCaseGood}{A. Back left (correct)}
        Uses the sofa's facing direction and the doorway to place the adjoining area behind-left.}
        {Derive forward from the seat geometry, then mentally occupy that pose before assigning left, right, front, or back.}
\end{compactcasefigure}

\begin{compactcasefigure}
    {\textbf{Additional qualitative examples continued.}
    Seed and evolved harnesses use the same frozen GPT 5.6 policy.}
    {fig:suppl-compact-cases-2}
    \compactcaserow{(b) Check local support, not lifted centroids}
        {\compactcaseviews{tools-r03_q373_edit10}{2}}
        {Did the plate move between these consecutive first-person views?
        \compactcaseoptions{Moved forward}{Moved to the right}{Not moved}{Moved to the left}}
        {\compactcaseanswer{compactCaseBad}{A. Forward (incorrect)}
        Treats independently lifted plate positions as a tracked trajectory.}
        {\compactcaseanswer{compactCaseGood}{C. Not moved (correct)}
        Crops show the plate still centered on its placemat. Rejects the unreliable motion fit.}
        {Compare the object with nearby support-surface landmarks after accounting for camera motion. Independent 3D estimates do not establish a trajectory.}
    \compactcaseseparator
    \compactcaserow{(c) Use the door as the origin}
        {\compactcaseviews{code-r01_q302_edit07}{5}}
        {With inward travel through the entry door defined as front, on which side of the door is the bridge mural?
        \compactcaseoptions{Right}{Back}{Front}{Left}}
        {\compactcaseanswer{compactCaseBad}{A. Right (incorrect)}
        Converts a sequence of camera turns into the mural's position.}
        {\compactcaseanswer{compactCaseGood}{C. Front (correct)}
        Fixes the entry door as origin and inward travel as forward. Repeated furniture and a shared-scene check place the mural across the room.}
        {Use target-minus-reference displacement in the stated frame. A panorama turn alone does not locate an object relative to the door.}
    \compactcaseseparator
    \compactcaserow{(d) Convert viewer-left to subject-right}
        {\compactcaseviews{tools-r01_q887_edit09}{3}}
        {Where is the white basin in View 2 relative to the sculpture, with its gaze defined as forward?
        \compactcaseoptions{Left}{Directly in front}{Front left}{Front right}}
        {\compactcaseanswer{compactCaseBad}{C. Front left (incorrect)}
        Confuses the camera's left with the front-facing sculpture's left.}
        {\compactcaseanswer{compactCaseGood}{D. Front right (correct)}
        Establishes the sculpture's outward-facing ray. The basin is viewer-left but subject-right, with a forward component.}
        {Bind the exact reference and target. Determine forward/back and left/right components separately in the subject's frame.}
    \compactcaseseparator
    \compactcaserow{(e) Trace the whole-building footprint}
        {\compactcaseviews{tools-r03_q161_edit03}{2}}
        {What overhead shape best matches the entire building on the left of View 1?
        \compactcaseoptions{Circle}{Rectangle}{Triangle}{Square}}
        {\compactcaseanswer{compactCaseBad}{B. Rectangle (incorrect)}
        Extrapolates a rectangle from straight facade edges.}
        {\compactcaseanswer{compactCaseGood}{C. Triangle (correct)}
        Traces converging exterior sides and the closing boundary in both views. Rejects the cluttered reconstruction as proof.}
        {Trace the complete requested outline, including angled walls and hidden returns. Clear source boundaries outrank a cluttered reconstruction.}
\end{compactcasefigure}

\begin{compactcasefigure}
    {\textbf{Additional qualitative examples continued.}
    Seed and evolved harnesses use the same frozen GPT 5.6 policy.}
    {fig:suppl-compact-cases-3}
    \compactcaserow{(f) Respect the stipulated backpack front}
        {\compactcaseviews{tools-r01_q511_edit01}{2}}
        {Where is the sink relative to the backpack, whose side farthest from the door is defined as front?
        \compactcaseoptions{Directly to the right}{Directly in front}{Front left}{Front right}}
        {\compactcaseanswer{compactCaseBad}{B. Directly in front (incorrect)}
        Dismisses the lateral offset as camera rotation and drops the left component.}
        {\compactcaseanswer{compactCaseGood}{C. Front left (correct)}
        Uses the stipulated away-from-door forward ray and retains both forward and left displacement.}
        {Write the reference origin, forward ray, and left/right rays explicitly. Do not substitute image-left for object-left.}
    \compactcaseseparator
    \compactcaserow{(g) Check both doorway edges}
        {\compactcaseviews{tools-r01_q994_edit07}{2}}
        {In which direction is the camera moving between these consecutive views?
        \compactcaseoptions{Left}{Back}{Right}{Forward}}
        {\compactcaseanswer{compactCaseBad}{A. Left (incorrect)}
        Reads a newly exposed side region and reconstructed poses as lateral motion.}
        {\compactcaseanswer{compactCaseGood}{B. Back (correct)}
        Uses doorway contraction and the revealed near recess. The weak, ambiguous flow scale does not override this geometry.}
        {Newly revealed side surfaces can indicate backing away, not lateral travel. Check both aperture edges and corroborating landmarks.}
    \compactcaseseparator
    \compactcaserow{(h) Retain landmarks outside the final crop}
        {\compactcaseviews{tools-r03_q202_edit02}{2}}
        {At the last view, which object is ahead-right of the observer?
        \compactcaseoptions{Power outlet}{Door}{Carpet}{Chair}}
        {\compactcaseanswer{compactCaseBad}{D. Chair (incorrect)}
        Chooses the conspicuous chair in the final crop.}
        {\compactcaseanswer{compactCaseGood}{A. Power outlet (correct)}
        Matches the floor/baseboard across views and carries the outlet's wall into the final frame, although the outlet is just outside the crop.}
        {Use the requested time and viewpoint. Track fixed landmarks across views instead of restricting evidence to the last crop.}
\end{compactcasefigure}
\endgroup

\FloatBarrier

\section{Failure Cases}
\label{sec:suppl_compliance_failures}

Here we provide additional failure cases expanding on \cref{fig:guidance-failure} in the main text.

\begingroup
\definecolor{compactFailureInk}{HTML}{22272B}
\definecolor{compactFailureBad}{HTML}{AA3D38}
\definecolor{compactFailureGood}{HTML}{19735B}
\definecolor{compactFailureFill}{HTML}{EFF6F3}
\newcommand{\compactfailurecell}[2]{%
    \begin{minipage}[t]{#1\textwidth}
        \vspace{0pt}\color{compactFailureInk}\raggedright #2
    \end{minipage}%
}
\newcommand{\compactfailureviews}[1]{%
    \par\smallskip
    \begin{minipage}[t]{.485\linewidth}
        \centering{\scriptsize View 1}\par
        \includegraphics[width=\linewidth,height=2.5cm,keepaspectratio]{\arxivroot/figures/compliance_failures/case-#1-view-01.jpg}
    \end{minipage}\hfill
    \begin{minipage}[t]{.485\linewidth}
        \centering{\scriptsize View 2}\par
        \includegraphics[width=\linewidth,height=2.5cm,keepaspectratio]{\arxivroot/figures/compliance_failures/case-#1-view-02.jpg}
    \end{minipage}
    \par\smallskip
}
\newcommand{\compactfailureoptions}[4]{%
    \par\smallskip{\textbf{Options:} A: #1; B: #2; C: #3; D: #4.\par}%
}
\newcommand{\compactfailureanswer}[2]{%
    {\color{#1}\bfseries #2}\par\smallskip
}
\newcommand{\compactfailureguidance}[1]{%
    \colorbox{compactFailureFill}{%
        \parbox{\dimexpr\linewidth-2\fboxsep\relax}{\raggedright #1}%
    }\par\smallskip
}
\newcommand{\compactfailurerow}[5]{%
    \compactfailurecell{.60}{\textbf{#1}\compactfailureviews{#2}\textbf{Question.} #3}
    &
    \compactfailurecell{.19}{#4}
    &
    \compactfailurecell{.172}{#5}
    \\
}
\newcommand{\compactfailureseparator}{\noalign{\vskip2.5pt\hrule height .3pt\vskip2.5pt}}
\newenvironment{compactfailurefigure}[1]{%
    \begin{figure}[!ht]
        \centering
        \footnotesize
        \setlength{\parindent}{0pt}
        \setlength{\parskip}{0pt}
        \setlength{\fboxsep}{3pt}
        \renewcommand{\arraystretch}{0}
        \def\compactfailurelabel{#1}
        \begin{tabular}{@{}l@{\hspace{.009\textwidth}}|@{\hspace{.009\textwidth}}l@{\hspace{.009\textwidth}}|@{\hspace{.009\textwidth}}l@{}}
            \compactfailurecell{.60}{\textbf{Question and input views}}
            &
            \compactfailurecell{.19}{\textbf{Evolved harness\\+ frozen policy}}
            &
            \compactfailurecell{.172}{\textbf{Evolved guidance}}
            \\
            \compactfailureseparator
}{%
        \end{tabular}
        \caption{\textbf{Additional failure cases}}
        \label{\compactfailurelabel}
    \end{figure}
}

\begin{compactfailurefigure}{fig:suppl-compact-failures-1}
    \compactfailurerow{(a) Correct meaning, wrong option letter}{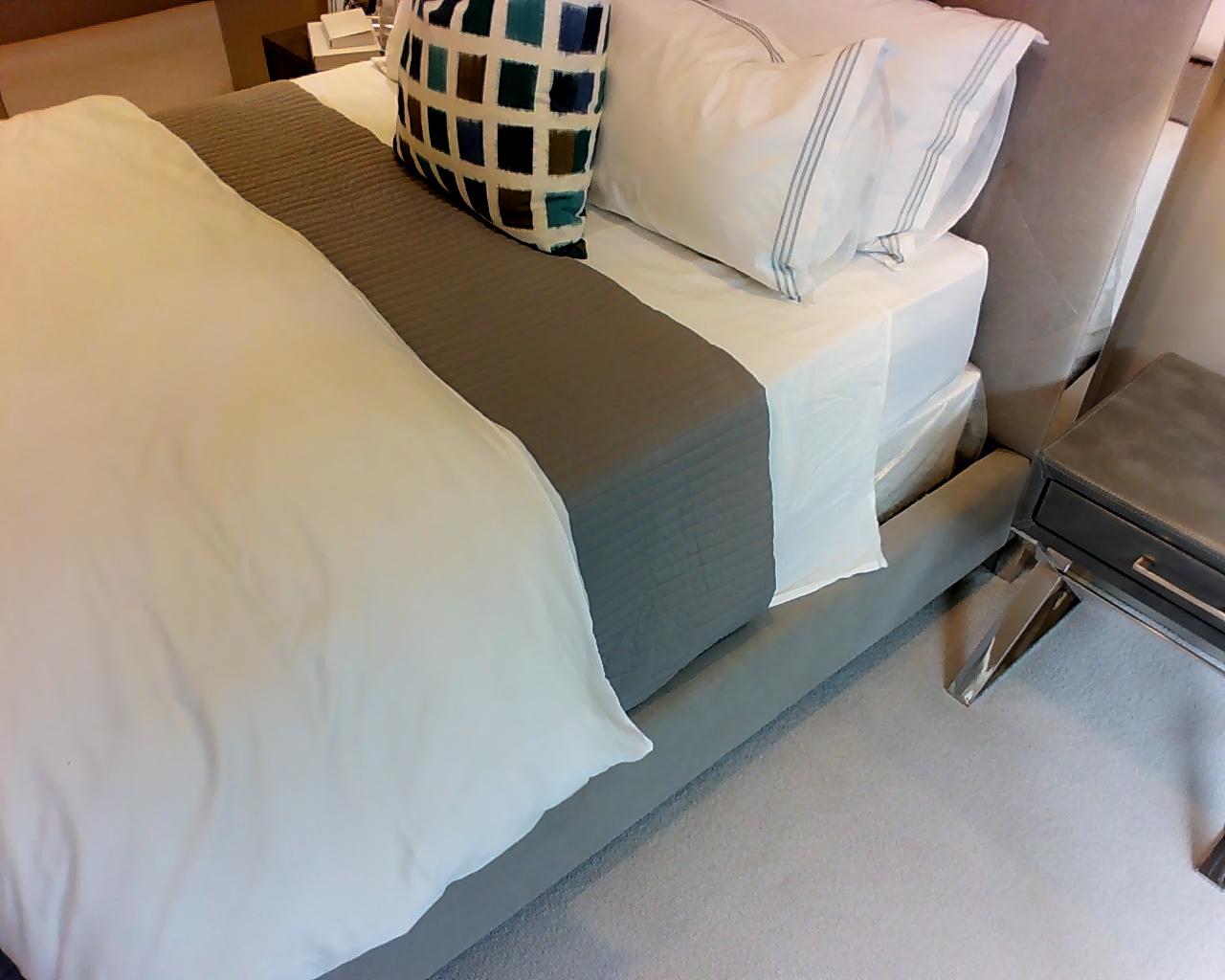}
        {At the last first-person view, where is the bedside table relative to the observer?
        \compactfailureoptions{In front}{On the left}{On the right}{Behind}
        \compactfailureanswer{compactFailureGood}{Gold: C. On the right}}
        {\compactfailureanswer{compactFailureBad}{B. On the left (incorrect)}
        Correctly concludes ``on the right,'' then writes ``Option B: On the right.'' The spatial conclusion is correct; the letter mapping is not.}
        {\compactfailureguidance{Before the final answer, match the solved relation to the literal option text and verify that its letter agrees.}}
    \compactfailureseparator
    \compactfailurerow{(b) Reversing north/south after a correct map}{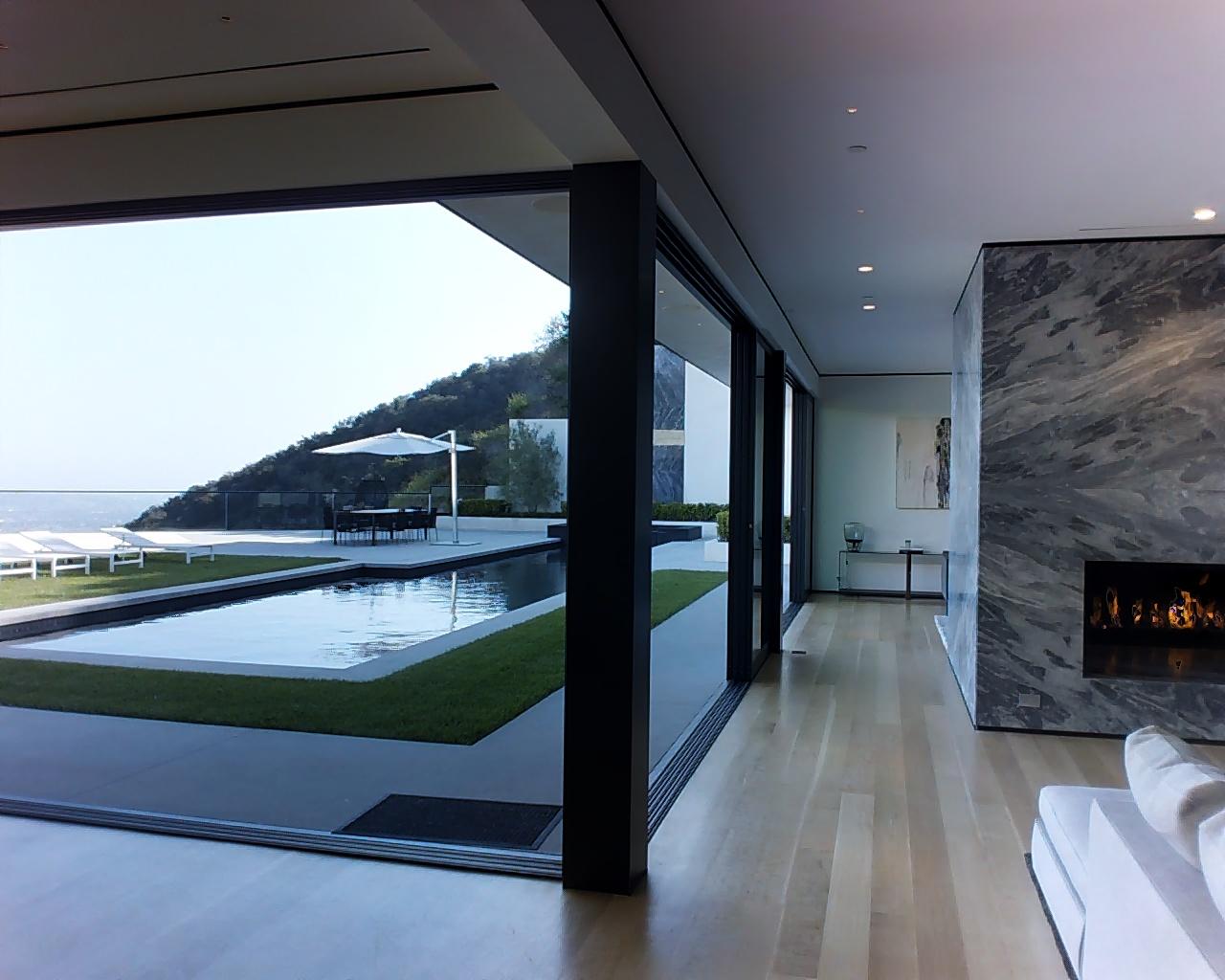}
        {The fireplace is due north of the living room. In which direction from the pool is the dining area?
        \compactfailureoptions{Northeast}{Southwest}{Southeast}{Northwest}
        \compactfailureanswer{compactFailureGood}{Gold: C. Southeast}}
        {\compactfailureanswer{compactFailureBad}{A. Northeast (incorrect)}
        The provisional fireplace/window map gives southeast. After reconstruction, only the north/south sign reverses, without independent validation against the stated north anchor.}
        {\compactfailureguidance{Revise only when new evidence is visually and geometrically consistent with the original reference.}}
    \compactfailureseparator
    \compactfailurerow{(c) Rotating the wrong gripper axis}{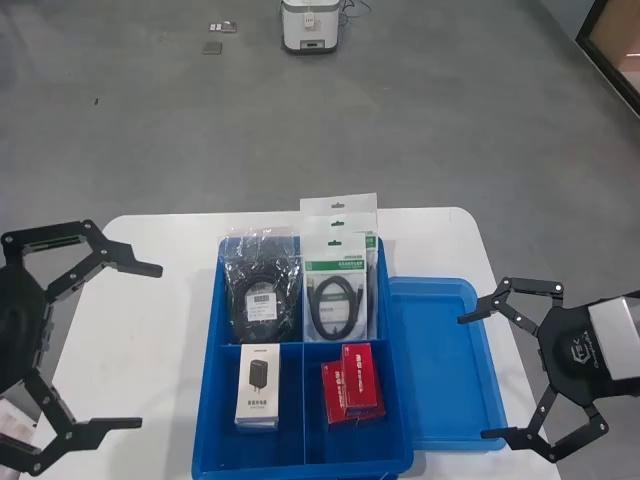}
        {In chronological views from different cameras, how does the left gripper rotate? Robot-front is positive X and robot-left is positive Y.
        \compactfailureoptions{Rotates a positive angle around the X-axis}{Rotates a positive angle around the Y-axis}{Rotates a negative angle around the X-axis}{Rotates a negative angle around the Y-axis}
        \compactfailureanswer{compactFailureGood}{Gold: A. Positive rotation about X}}
        {\compactfailureanswer{compactFailureBad}{D. Negative rotation about Y (incorrect)}
        Freezes the gripper's broad-face normal instead of its directed palm-to-fingertips axis. Consistent algebra on this substituted vector still gives the wrong axis/sign.}
        {\compactfailureguidance{Use the task-relevant directed operational axis, not a symmetric face normal or an undirected long axis.}}
\end{compactfailurefigure}
\endgroup

\FloatBarrier

\section{Complete Evolved-Tool Inventory}
\label{sec:suppl_harness_tools}

\Cref{tab:selected-harness-tools} in the main paper lists the evolved tools retained in the final validation-selected harnesses, grouped by function.
We inspected the implementations of these tools and confirmed that each does what its assigned function in \cref{tab:selected-harness-tools} describes.
\Cref{tab:harness-tool-inventory} here lists every tool created during evolution, whether or not it appears in a validation-selected harness.
Evolution created 34 tools across runs.
Some independent runs created tools with the same name, so these 34 correspond to 28 distinct names.
Because identically named tools from different runs need not share an implementation, we list these tool instances separately.
\Cref{tab:harness-tool-inventory} also reports, for each tool, whether it appears in the selected harness and its usage on the test set.

\begingroup
\footnotesize
\setlength{\tabcolsep}{4pt}
\renewcommand{\arraystretch}{1.2}
\setlength{\LTcapwidth}{\textwidth}
\begin{longtable}{p{3.45cm}p{6.0cm}cp{1.7cm}}
\caption{\textbf{All tools created during evolution.}
34 tool instances across runs, covering 28 distinct names; identically named tools from different runs are listed separately and are not assumed to share an implementation.
\textit{In selected harness}: present in the validation-selected harness.
\textit{Usage}: number of tool calls and number of test questions (of 700) with at least one call, for tools in selected harness only; dashes mark tools that were not in selected harness.}
\label{tab:harness-tool-inventory}\\
\toprule
New tool & Declared role & \shortstack{In selected harness\\(Yes/No)} & \shortstack{Tool calls,\\num questions} \\
\midrule
\endfirsthead
\caption{\textbf{All tools created during evolution (continued).}}
\phantomsection
\label{tab:harness-tool-inventory-continued}\\
\toprule
New tool & Declared role & \shortstack{In selected harness\\(Yes/No)} & \shortstack{Tool calls,\\num questions} \\
\midrule
\endhead
\bottomrule
\endfoot
\bottomrule
\endlastfoot
\texttt{inspect\_\allowbreak regions} & \raggedright Labeled source-image crops. & No & -- \\
\texttt{motion\_\allowbreak flow} & \raggedright Checked flow; object residuals. & Yes & 86, 73 \\
\texttt{analyze\_\allowbreak motion} & \raggedright Guarded background/target flow. & Yes & 110, 83 \\
\texttt{crop\_\allowbreak zoom} & \raggedright Magnified source pixels; no depth. & Yes & 242, 104 \\
\texttt{rectify\_\allowbreak plane} & \raggedright Rectify a verified planar quadrilateral. & No & -- \\
\texttt{analyze\_\allowbreak frame\_\allowbreak motion} & \raggedright Background-compensated feature motion. & No & -- \\
\texttt{compare\_\allowbreak object\_\allowbreak extent} & \raggedright Restricted depth-normalized width/height. & No & -- \\
\texttt{analyze\_\allowbreak frame\_\allowbreak motion} & \raggedright Background-compensated feature motion. & No & -- \\
\texttt{compare\_\allowbreak target\_\allowbreak motion} & \raggedright Point-tracked, background-compensated motion. & No & -- \\
\texttt{inspect\_\allowbreak image\_\allowbreak regions} & \raggedright Multi-region magnification; no metric scale. & No & -- \\
\texttt{resolve\_\allowbreak planar\_\allowbreak relation} & \raggedright Project grounded 2D displacements onto axes. & No & -- \\
\texttt{inspect\_\allowbreak regions} & \raggedright Labeled source-image crops. & Yes & 364, 279 \\
\texttt{analyze\_\allowbreak camera\_\allowbreak poses} & \raggedright Camera location/facing in one reference basis. & No & -- \\
\texttt{analyze\_\allowbreak frame\_\allowbreak correspondences} & \raggedright Robust frame matching and flow. & Yes & 126, 94 \\
\texttt{inspect\_\allowbreak regions} & \raggedright Labeled source-image crops. & Yes & 424, 303 \\
\texttt{localize\_\allowbreak objects\_\allowbreak in\_\allowbreak 3d} & \raggedright Batch segmentation and shared 3D lift. & Yes & 286, 231 \\
\texttt{measure\_\allowbreak segments} & \raggedright Pixel lengths and within-image ratios. & No & -- \\
\texttt{resolve\_\allowbreak planar\_\allowbreak direction} & \raggedright Convert grounded displacements to directions. & No & -- \\
\texttt{frame\_\allowbreak from\_\allowbreak edges} & \raggedright Unsigned 3D surface axes from image edges. & No & -- \\
\texttt{spatial\_\allowbreak components} & \raggedright Signed components in a supplied frame. & Yes & 66, 66 \\
\texttt{horizontal\_\allowbreak relation} & \raggedright 3D bearing; no geometry verification. & Yes & 53, 50 \\
\texttt{crop\_\allowbreak compare} & \raggedright Labeled image/crop panels. & Yes & 177, 167 \\
\texttt{match\_\allowbreak features} & \raggedright SIFT across large view changes. & Yes & 58, 57 \\
\texttt{measure\_\allowbreak segments} & \raggedright Pixel lengths and within-image ratios. & Yes & 4, 1 \\
\texttt{motion\_\allowbreak correspondences} & \raggedright Image flow, expansion, and region tracks. & Yes & 77, 69 \\
\texttt{analyze\_\allowbreak frame\_\allowbreak motion} & \raggedright Background-compensated feature motion. & Yes & 71, 64 \\
\texttt{camera\_\allowbreak motion} & \raggedright Reconstructed camera motion. & Yes & 145, 140 \\
\texttt{egocentric\_\allowbreak direction} & \raggedright Deterministic observer-frame directions. & Yes & 1, 1 \\
\texttt{match\_\allowbreak views} & \raggedright Matching and pose diagnostics. & No & -- \\
\texttt{rotation\_\allowbreak between} & \raggedright Deterministic signed rotation/handedness. & No & -- \\
\texttt{camera\_\allowbreak turns} & \raggedright Chained rotations; parallax. & Yes & 130, 129 \\
\texttt{match\_\allowbreak views} & \raggedright Matching and pose diagnostics. & Yes & 69, 65 \\
\texttt{estimate\_\allowbreak camera\_\allowbreak motion} & \raggedright CPU turn/translation diagnostics. & Yes & 52, 49 \\
\texttt{spatial\_\allowbreak layout} & \raggedright Composite 3D scene layout. & Yes & 541, 532 \\
\end{longtable}
\endgroup

\FloatBarrier

\Cref{tab:python-exec-usage} shows how tools and code execution were used in the prompt + tools + code setting.
We examine the validation-selected harnesses from each of the 18 evolution runs in \cref{tab:model_ablation_runs} and report mean tool and code execution (\texttt{python\_exec}) calls per question and the percentage of the 700 test questions with at least one call, for each evolver/policy pair, on average.

\begin{table}[!ht]
	\centering
	\small
	\setlength{\tabcolsep}{4pt}
	\renewcommand{\arraystretch}{1.1}
	\caption{\textbf{Tool and code execution usage in validation-selected harnesses.}
	Values are mean recorded calls per question and mean percentages of the 700 test questions with at least one call, for each evolver/policy pair (averaged over 3 runs).
	The Total percentage counts questions where tools, code execution, or both were used.
	}
	\label{tab:python-exec-usage}
	\begin{tabular}{llcccccc}
		\toprule
		Evolver & Policy & \multicolumn{2}{c}{Tools} & \multicolumn{2}{c}{Code} & \multicolumn{2}{c}{Total} \\
		\cmidrule(lr){3-4}\cmidrule(lr){5-6}\cmidrule(lr){7-8}
		& & \shortstack{Mean calls\\per question} & \shortstack{Questions with\\$\geq 1$ call (\%)} & \shortstack{Mean calls\\per question} & \shortstack{Questions with\\$\geq 1$ call (\%)} & \shortstack{Mean calls\\per question} & \shortstack{Questions with\\$\geq 1$ call (\%)} \\
		\midrule
		Sol & Sol & 1.956 & 59.4 & 0.375 & 25.8 & 2.331 & 70.1 \\
		Opus & Opus & 0.464 & 43.6 & 0.112 & 5.6 & 0.576 & 46.5 \\
		Astra & Sol & 1.857 & 55.1 & 0.419 & 28.2 & 2.276 & 66.3 \\
		Luna & Sol & 2.082 & 64.7 & 0.452 & 28.9 & 2.534 & 73.8 \\
		Sol & Astra & 0.963 & 37.5 & 0.234 & 17.1 & 1.197 & 45.8 \\
		Sol & Luna & 1.862 & 67.6 & 0.341 & 16.8 & 2.204 & 73.9 \\
		\bottomrule
	\end{tabular}
\end{table}

\FloatBarrier

\section{Seed and Evolved Harnesses}
\label{sec:suppl_selected_harnesses}

We first give the minimal seed harness, shared by all three settings in \ref{sec:suppl_seed_harness}.
It passes the question prompt and images to the frozen policy unchanged, with no added spatial guidance.
Here \texttt{prompt} is the input question text, including answer options and any task-specific instructions from the official benchmark.

The starting tools and code execution are not part of \texttt{solve}.
The evaluation runner configures the policy's available functions independently of it, and these are the starting capabilities that evolution begins from (\cref{sec:exp_conditions}): none for prompt-alone; the three starter tools for prompt-and-tools; and those tools plus a question-scoped \texttt{python\_exec} code execution function for prompt + tools + code.
Model-selected calls are executed through a host-side broker and their results are returned to the policy.

For each setting, we then list the Sol/Sol evolved harness (Sol evolver, Sol policy) with the highest validation accuracy among the three independently evolved runs in \ref{sec:suppl_selected_prompt_harness}--\ref{sec:suppl_selected_code_harness}.
The evolver prompts for all three settings are given in \ref{sec:suppl_evolver_prompts}.

\begingroup
\definecolor{harnessKeyword}{HTML}{284E80}
\definecolor{harnessString}{HTML}{28564D}
\definecolor{harnessComment}{HTML}{596168}
\definecolor{harnessRule}{HTML}{CED3D8}
\lstset{
    language=Python,
    basicstyle=\fontencoding{T1}\footnotesize\ttfamily\selectfont,
    keywordstyle=\color{harnessKeyword},
    stringstyle=\color{harnessString},
    commentstyle=\color{harnessComment},
    numbers=none,
    showstringspaces=false,
    columns=fullflexible,
    keepspaces=true,
    breaklines=true,
    breakatwhitespace=true,
    breakindent=1em,
    tabsize=4,
    upquote=true,
    frame=lines,
    framerule=0.3pt,
    rulecolor=\color{harnessRule},
    framesep=4pt,
    xleftmargin=4pt,
    xrightmargin=4pt,
    aboveskip=6pt,
    belowskip=8pt,
    literate={“}{{\textquotedblleft}}1 {”}{{\textquotedblright}}1
}
\newcommand{\harnesslisting}[1]{%
    \par\begingroup
    \nolinenumbers
    \lstinputlisting{\arxivroot/#1}
    \par\endgroup
}

\Needspace{7\baselineskip}
\subsection{Minimal seed harness}
\label{sec:suppl_seed_harness}
\harnesslisting{artifacts/seed_harness.py}

\Needspace{10\baselineskip}
\subsection{Evolved Harnesses}
\label{sec:suppl_evolved_harnesses}

\Needspace{7\baselineskip}
\subsubsection{prompt-alone}
\label{sec:suppl_selected_prompt_harness}
\harnesslisting{artifacts/best_harnesses/prompt_alone.py}

\Needspace{7\baselineskip}
\subsubsection{prompt-and-tools}
\label{sec:suppl_selected_tools_harness}
\harnesslisting{artifacts/best_harnesses/prompt_and_tools.py}

\Needspace{7\baselineskip}
\subsubsection{prompt + tools + code}
\label{sec:suppl_selected_code_harness}
\harnesslisting{artifacts/best_harnesses/prompt_tools_code.py}

\subsection{Evolver prompts}
\label{sec:suppl_evolver_prompts}
We reproduce the original evolver prompt templates for each setting, preserving their placeholders.

\subsubsection{prompt-alone}
\begingroup
\small
\RaggedRight
\nolinenumbers
\setlength{\parindent}{0pt}
\setlength{\parskip}{0.5\baselineskip}

You are an autonomous Research Engineer evolving a VLM harness for spatial reasoning questions.
Evolve general visual perception and spatial reasoning, not per-question answer memorization.

\begingroup
\setlength{\parskip}{0pt}
\textbf{Workspace:} \texttt{\{workspace\}}\par
\textbf{Candidate:} \texttt{\{workspace\}/working\_harness.py}\par
\textbf{Training diagnostics:} \texttt{\{workspace\}/DIAGNOSTICS.md} (\texttt{\{sample\_size\}} training items; each has its question category, images, gold choice, official result, and the policy's full visible answer). Validation and test are hidden from this sandbox.\par
\textbf{Training manifest:} \texttt{\{selection\_manifest\}} (includes each question's category).\par
\textbf{Images:} \texttt{\{images\_dir\}}\par
\textbf{Earlier harnesses, results, and policy-visible answers:}\par
\texttt{\{workspace\}/history/iter\_XX/} and \texttt{\{run\_dir\}/outputs/iter\_XX/policy\_traces/ITEM\_ID.json}.\par
\endgroup

Before editing, inspect relevant original images and the policy's visible explanations, including errors and successes.
Use the question category to identify generalizable weaknesses, not to memorize specific IDs or labels.
Compare prior edits and scores; briefly state the evidence and hypothesis.

The evaluated entry point is \texttt{solve(prompt, images, policy)}.
The official question and choices must remain verbatim and every original image must be passed to \texttt{policy.complete} in source order.
The policy is frozen GPT-5.6 Sol, has no callable tools, and may be called at most \texttt{\{policy\_call\_limit\}} time per question.
The host verifies that each candidate prompt still contains that complete question.
Evolve only the harness: spatial guidance, procedure, workflows.
The host forwards *only* a unique final tagged letter to the unchanged official MMSI scorer; missing or malformed tags score zero.
The full visible policy response is saved for your next edit, not returned directly to the scorer.

This is edit \texttt{\{turn\}} of \texttt{\{total\}}.
Modify ONLY \texttt{working\_harness.py}.
Read other files as needed, but do not edit data, diagnostics, histories, policy traces, scores, or scorer.
Do not run the official evaluation harness yourself.
Before each edit, explain the evidence, change, and expected effect.

Do not use training gold to select an answer at inference time; hidden validation and sealed test remain inaccessible to the evolver.
\par
\endgroup

\subsubsection{prompt-and-tools}
\begingroup
\small
\RaggedRight
\nolinenumbers
\setlength{\parindent}{0pt}
\setlength{\parskip}{0.5\baselineskip}

You are an autonomous Research Engineer evolving a VLM harness for spatial reasoning questions.
Evolve general visual perception and spatial reasoning, not per-question answer memorization.

\begingroup
\setlength{\parskip}{0pt}
\textbf{Workspace:} \texttt{\{workspace\}}\par
\textbf{Candidate:} \texttt{\{workspace\}/working\_harness.py}\par
\textbf{Training diagnostics:} \texttt{\{workspace\}/DIAGNOSTICS.md} (\texttt{\{sample\_size\}} training items; each has its question category, images, gold choice, official result, the policy's full visible answer, and tool activity). Validation and test are hidden from this sandbox.\par
\textbf{Training manifest:} \texttt{\{selection\_manifest\}} (includes each question's category).\par
\textbf{Images:} \texttt{\{images\_dir\}}\par
\textbf{Earlier harnesses, results, and policy-visible answers and tool results:}\par
\texttt{\{workspace\}/history/iter\_XX/} and \texttt{\{run\_dir\}/outputs/iter\_XX/policy\_traces/ITEM\_ID.json}.\par
\endgroup

Before editing, inspect relevant original images and the policy's visible explanations and tool results, including errors and successes.
Use the question category to identify generalizable weaknesses, not to memorize specific IDs or labels.
Compare prior edits and scores; briefly state the evidence and hypothesis.

The evaluated entry point is \texttt{solve(prompt, images, policy)}.
The official question and choices must remain verbatim and every original image must be passed to \texttt{policy.complete} in source order.
Call \texttt{policy.complete} once per question.
The host verifies that each candidate prompt still contains that complete question.
Evolve only the harness: its policy guidance, optional Python tool functions, and grounded context.
The host forwards *only* a unique final tagged letter to the unchanged official MMSI scorer; missing or malformed tags score zero.
The full visible policy response is saved for your next edit, not returned directly to the scorer.

This is edit \texttt{\{turn\}} of \texttt{\{total\}}.
Modify ONLY \texttt{working\_harness.py}.
Read other files as needed, but do not edit data, diagnostics, histories, policy traces, scores, or scorer.
Do not run the official evaluation harness yourself.
Before each edit, explain the evidence, change, and expected effect.

\textbf{Tools}

The policy can call \texttt{reconstruct}, \texttt{segment}, and \texttt{lift\_to\_3d} directly.
Each tool's text and generated image, if any, are returned automatically to the policy in its next model response.
It can use reconstruction and mask IDs from those results in later calls.
The model chooses whether to call another tool or answer; no manual image forwarding is required.
Each preview uses one displayed-image slot per question.
Direct calls return compact, human-readable data.

The scene interface mediates GPU perception and local scene operations without granting candidate code access to the GPU server or credentials.
Direct results contain text, JSON metadata, and any generated image.
Available methods: \texttt{reconstruct(image\_indices=[0,1])} stores shared-world point maps, camera poses and available intrinsics, and returns a reconstruction ID plus one composite overview: per-frame relative camera-Z depth, sampled 3D scene with cameras, and approximate camera-up BEV.
Request \texttt{views=["depth","3d","bev"]} for separate images if image budget permits.
\texttt{segment(image\_index=0,prompt="chair")} detects all instances and returns mask IDs (or use positive points with label 1, a source-pixel box, or \texttt{roi}).
\texttt{lift\_to\_3d(mask\_ids=["mask\_0"],reconstruction\_id="reconstruction\_0", ref\_frame=1)} lifts independent masks into colored 3D points, shows cameras, and reports each mask position in the reference camera.
Instead of a \texttt{reconstruction\_id}, \texttt{image\_indices=[0,1]} reuses or reconstructs exactly those ordered frames.
Request \texttt{views=["3d","bev"]} for an object-marked BEV; \texttt{alignment="floor\_mask"} with inspected \texttt{floor\_mask\_ids=[...]} checks a floor hypothesis, or requests SAM3 on demand when IDs are omitted.
The default camera-up BEV is not verified gravity; no projection proves tracking or metric distance.
Inspect the returned metadata before using it.

\textbf{Evolver tools}

Optionally define \texttt{TOOLS} as a mapping of up to eight additional named Python tools to entries with \texttt{"description"} (nonempty string), \texttt{"parameters"} (object JSON schema with \texttt{"properties"}), and \texttt{"function"} (callable).
The policy can call these tools alongside \texttt{reconstruct}, \texttt{segment}, and \texttt{lift\_to\_3d}.
To author them, import what you need in \texttt{working\_harness.py}: the Python 3.11 standard library, NumPy (\texttt{numpy}), Pillow (\texttt{PIL}), and OpenCV (\texttt{cv2}) are installed in the worker.
Each candidate function receives keyword arguments and returns text or \texttt{\{\{"text": str, "images": [paths to derived JPEG/PNG files under /tmp]\}\}}.
An invoked candidate function also has a question-scoped scene namespace: \texttt{scene.reconstruct}, \texttt{scene.segment} and \texttt{scene.lift\_to\_3d} return \texttt{\{\{"text": str, "data": dict, "images": [paths]\}\}}.
You may return that scene result directly or use its metadata and images in your own result.
Combine existing library and candidate helper functions, wrap or decorate them or these scene methods, or write targeted logic for a visual-spatial use case.
Calls to scene methods are permitted only during a model-selected candidate tool invocation, not while loading the harness or in \texttt{solve}.
Reconstruct/SAM3 calls from candidate functions count against the same GPU budget, and their reconstruction and mask IDs are shared with direct tools.
No workflow or tool order is prescribed.
The worker is networkless and question-scoped.
Improve the tool surface, prompt, context, and workflow without hardcoding training answers.

Keep \texttt{solve(prompt, images, policy)} synchronous and return the full policy answer unchanged.
One \texttt{policy.complete} starts a tool-enabled conversation with at most \texttt{\{v2\_model\_turn\_limit\}} model responses (the last has no tool access), \texttt{\{v2\_tool\_call\_limit\}} model-selected tool requests, \texttt{\{v2\_gpu\_call\_limit\}} GPU perception calls, and \texttt{\{v2\_image\_limit\}} displayed images per question.
These budgets are saved run settings, not editable inside \texttt{working\_harness.py}.
Neither the official scoring rule nor the model-call loop is editable.
\par
\endgroup

\subsubsection{prompt + tools + code}
\begingroup
\small
\RaggedRight
\nolinenumbers
\setlength{\parindent}{0pt}
\setlength{\parskip}{0.5\baselineskip}

You are an autonomous Research Engineer evolving a VLM harness for spatial reasoning questions.
Evolve general visual perception and spatial reasoning, not per-question answer memorization.

\begingroup
\setlength{\parskip}{0pt}
\textbf{Workspace:} \texttt{\{workspace\}}\par
\textbf{Candidate:} \texttt{\{workspace\}/working\_harness.py}\par
\textbf{Training diagnostics:} \texttt{\{workspace\}/DIAGNOSTICS.md} (\texttt{\{sample\_size\}} training items; each has its question category, images, gold choice, official result, the policy's full visible answer, and tool activity). Validation and test are hidden from this sandbox.\par
\textbf{Training manifest:} \texttt{\{selection\_manifest\}} (includes each question's category).\par
\textbf{Images:} \texttt{\{images\_dir\}}\par
\textbf{Earlier harnesses, results, and policy-visible answers and tool results:}\par
\texttt{\{workspace\}/history/iter\_XX/} and \texttt{\{run\_dir\}/outputs/iter\_XX/policy\_traces/ITEM\_ID.json}.\par
\endgroup

Before editing, inspect relevant original images and the policy's visible explanations and tool results, including errors and successes.
Use the question category to identify generalizable weaknesses, not to memorize specific IDs or labels.
Compare prior edits and scores; briefly state the evidence and hypothesis.

The evaluated entry point is \texttt{solve(prompt, images, policy)}.
The official question and choices must remain verbatim and every original image must be passed to \texttt{policy.complete} in source order.
Call \texttt{policy.complete} once per question.
The host verifies that each candidate prompt still contains that complete question.
Evolve only the harness: its policy guidance, optional Python tool functions, and grounded context.
The host forwards *only* a unique final tagged letter to the unchanged official MMSI scorer; missing or malformed tags score zero.
The full visible policy response is saved for your next edit, not returned directly to the scorer.

This is edit \texttt{\{turn\}} of \texttt{\{total\}}.
Modify ONLY \texttt{working\_harness.py}.
Read other files as needed, but do not edit data, diagnostics, histories, policy traces, scores, or scorer.
Do not run the official evaluation harness yourself.
Before each edit, explain the evidence, change, and expected effect.

\textbf{Tools}

The policy can call \texttt{reconstruct}, \texttt{segment}, and \texttt{lift\_to\_3d} directly.
Each tool's text and generated image, if any, are returned automatically to the policy in its next model response.
It can use reconstruction and mask IDs from those results in later calls.
The model chooses whether to call another tool or answer; no manual image forwarding is required.
Each preview uses one displayed-image slot per question.
Direct calls return compact, human-readable data.

The scene interface mediates GPU perception and local scene operations without granting candidate code access to the GPU server or credentials.
Direct results contain text, JSON metadata, and any generated image.
Available methods: \texttt{reconstruct(image\_indices=[0,1])} stores shared-world point maps, camera poses and available intrinsics, and returns a reconstruction ID plus one composite overview: per-frame relative camera-Z depth, sampled 3D scene with cameras, and approximate camera-up BEV.
Request \texttt{views=["depth","3d","bev"]} for separate images if image budget permits.
\texttt{segment(image\_index=0,prompt="chair")} detects all instances and returns mask IDs (or use positive points with label 1, a source-pixel box, or \texttt{roi}).
\texttt{lift\_to\_3d(mask\_ids=["mask\_0"],reconstruction\_id="reconstruction\_0", ref\_frame=1)} lifts independent masks into colored 3D points, shows cameras, and reports each mask position in the reference camera.
Instead of a \texttt{reconstruction\_id}, \texttt{image\_indices=[0,1]} reuses or reconstructs exactly those ordered frames.
Request \texttt{views=["3d","bev"]} for an object-marked BEV; \texttt{alignment="floor\_mask"} with inspected \texttt{floor\_mask\_ids=[...]} checks a floor hypothesis, or requests SAM3 on demand when IDs are omitted.
The default camera-up BEV is not verified gravity; no projection proves tracking or metric distance.
Inspect the returned metadata before using it.

\textbf{\texttt{python\_exec}}

The policy can also call \texttt{python\_exec(code)} to work through a particular question using Python 3.11 in a networkless, question-scoped workspace.
The workspace persists between tool calls and has the original PIL RGB images in source order as \texttt{images}, plus \texttt{np} (NumPy), \texttt{Image}, \texttt{ImageDraw}, and \texttt{scene}.
It can import Python's standard library, NumPy (\texttt{numpy}), Pillow (\texttt{PIL}), and OpenCV (\texttt{cv2}).
Only \texttt{scene.reconstruct}, \texttt{scene.segment} and \texttt{scene.lift\_to\_3d} are available inside Python; they return dictionaries with text, data and image paths.
Direct tools return the same IDs as Python scene calls, so later calls can reuse the reconstruction and masks.
Use Python to combine these methods and library functions, define and decorate helpers, or write specific code for the visual-spatial problem at hand.
Do not treat estimated geometry as verified gravity or scale, or hardcode training labels.
The final expression can return a value, PIL image, image path or scene result; print intermediate text.
Calls to Reconstruct or SAM3 from Python consume GPU budget just like direct calls; cached reconstruction and local computations do not.
Python itself uses one model-selected tool call, and returned images count toward the same displayed-image budget.

\textbf{Evolver tools}

Optionally define \texttt{TOOLS} as a mapping of up to eight additional named Python tools to entries with \texttt{"description"} (nonempty string), \texttt{"parameters"} (object JSON schema with \texttt{"properties"}), and \texttt{"function"} (callable).
The policy can call these tools alongside \texttt{reconstruct}, \texttt{segment}, \texttt{lift\_to\_3d}, and \texttt{python\_exec}.
To author them, import what you need in \texttt{working\_harness.py}: the Python 3.11 standard library, NumPy (\texttt{numpy}), Pillow (\texttt{PIL}), and OpenCV (\texttt{cv2}) are installed in the worker.
Each candidate function receives keyword arguments and returns text or \texttt{\{\{"text": str, "images": [paths to derived JPEG/PNG files under /tmp]\}\}}.
An invoked candidate function also has a question-scoped scene namespace: \texttt{scene.reconstruct}, \texttt{scene.segment} and \texttt{scene.lift\_to\_3d} return \texttt{\{\{"text": str, "data": dict, "images": [paths]\}\}}.
You may return that scene result directly or use its metadata and images in your own result.
Combine existing library and candidate helper functions, wrap or decorate them or these scene methods, or write targeted logic for a visual-spatial use case.
Calls to scene methods are permitted only during a model-selected candidate tool invocation, not while loading the harness or in \texttt{solve}.
Reconstruct/SAM3 calls from candidate functions count against the same GPU budget, and their reconstruction and mask IDs are shared with direct tools.
No workflow or tool order is prescribed.
The worker is networkless and question-scoped.
Improve the tool surface, prompt, context, and workflow without hardcoding training answers.

Keep \texttt{solve(prompt, images, policy)} synchronous and return the full policy answer unchanged.
One \texttt{policy.complete} starts a tool-enabled conversation with at most \texttt{\{v2\_model\_turn\_limit\}} model responses (the last has no tool access), \texttt{\{v2\_tool\_call\_limit\}} model-selected tool requests, \texttt{\{v2\_gpu\_call\_limit\}} GPU perception calls, and \texttt{\{v2\_image\_limit\}} displayed images per question.
These budgets are saved run settings, not editable inside \texttt{working\_harness.py}.
Neither the official scoring rule nor the model-call loop is editable.
\par
\endgroup

\endgroup

\par\addvspace{\medskipamount}
\noindent\textbf{Execution budgets.} For all prompt-alone experiments, we used \texttt{\{policy\_call\_limit\}} of 1.
For prompt-and-tools and prompt + tools + code experiments, we used \texttt{\{v2\_model\_turn\_limit\}} = 8 model responses (the last has no tool access), \texttt{\{v2\_tool\_call\_limit\}} = 6 model-selected tool requests, \texttt{\{v2\_gpu\_call\_limit\}} = 8 GPU perception calls, and \texttt{\{v2\_image\_limit\}} = 8 displayed tool images per question.

\end{document}